\PassOptionsToClass{design=modern}{elementpreprint}
\documentclass{elementpreprint}
\providecommand{\doublequoted}[1]{\textquotedblleft #1\textquotedblright}
\providecommand{\emphasis}[1]{\emph{#1}}
\providecommand{\latinphrase}[1]{\textit{#1}}
\providecommand{\commentAlt}[1]{}
\providecommand{\commentLongAlt}[1]{}
\providecommand{\preprintnotice}[1]{\def\epHtmlNotice{#1}}
\providecommand{\copyrightline}[1]{\def\epHtmlCopyright{#1}}
\providecommand{\openingnote}[1]{\par\noindent #1\par}

\ifcsname ep@bibfont\endcsname\ifcsname lx@tag\endcsname\else \fi\fi
\renewenvironment{boxedtext}[2][]{\par\hrule\par\noindent\textbf{#2}\par}{\par\noindent\hrulefill\par}
\ifcsname ep@bibfont\endcsname \fi
\let\epHtmlMaketitle\maketitle
\def\epHtmlMaketitleNew{\epHtmlMaketitle
  \par\noindent\epHtmlNotice\par\noindent\epHtmlCopyright\par}
\let\maketitle\epHtmlMaketitleNew
\let\epHtmlFootnote\footnote
\def\epHtmlFootnoteNew{\mbox{}\epHtmlFootnote}
\let\footnote\epHtmlFootnoteNew

\def\BCnt#1{\ifcase#1\or a\or b\or c\or d\or e\or f\or g\or h\or i\or j\or k\or l\fi}
\def\APACmonth#1{\ifcase#1\or January\or February\or March\or April\or May\or June\or
  July\or August\or September\or October\or November\or December\or Winter\or Spring\or
  Summer\or Fall\else #1\fi}

\def\APACrefYearMonthDay#1#2#3{(#1%
  \ifx\relax#2\relax
    \ifx\relax#3\relax\else, #3\fi
  \else
    , #2\ifx\relax#3\relax\else~#3\fi
  \fi)}

\def\APACjournalVolNumPages#1#2#3#4{\emph{#1}%
  \ifx\relax#2\relax\else, \emph{#2}\fi
  \ifx\relax#3\relax\else(#3)\fi
  \ifx\relax#4\relax\else, #4\fi}
\def\APACaddressPublisher#1#2{%
  \ifx\relax#1\relax
    #2%
  \else
    #1\ifx\relax#2\relax\else: #2\fi
  \fi}
\def\APACrefnote#1{\ifx\relax#1\relax\else(#1)\fi}

\def\doi{\begingroup\catcode`\_=12 \epHtmlDoi}
\def\epHtmlDoi#1{doi: \href{https://doi.org/#1}{#1}\endgroup}
\def\epHtmlUrlPre#1{#1\epHtmlUrlLabel}
\def\epHtmlUrlLabel{\csname @ifnextchar\endcsname[{\epHtmlUrlDated}{Retrieved from }}
\def\epHtmlUrlDated[#1]{Retrieved #1, from }
\ifdefined\BeforeBeginEnvironment
  \BeforeBeginEnvironment{APACrefURL}{\epHtmlUrlPre}
\fi
\let\epHtmlCitep\citep
\def\epHtmlBare{\bgroup\csname @@cite@noparens\endcsname\epHtmlCitep}
\def\epHtmlCitepNew{\csname @ifstar\endcsname{\epHtmlCitepOpt{*}}{\epHtmlCitepOpt{}}}
\def\epHtmlCitepOpt#1{\csname @ifnextchar\endcsname[{\epHtmlCitepA{#1}}{\epHtmlCitep#1}}
\def\epHtmlCitepA#1[#2]{\csname @ifnextchar\endcsname[{\epHtmlCitepB{#1}[#2]}{\epHtmlCitep#1[#2]}}
\def\epHtmlCitepB#1[#2][#3]#4{%
  \ifx\relax#3\relax
    \ifx\relax#2\relax
      \epHtmlCitep#1{#4}%
    \else
      (#2 \epHtmlBare#1{#4}\egroup)%
    \fi
  \else
    \epHtmlCitep#1[#2][#3]{#4}%
  \fi}
\def\epHtmlCitealp{\csname @ifstar\endcsname{\epHtmlCitealpOpt{*}}{\epHtmlCitealpOpt{}}}
\def\epHtmlCitealpOpt#1{\csname @ifnextchar\endcsname[{\epHtmlCitealpA{#1}}{\epHtmlCitealpN{#1}}}
\def\epHtmlCitealpN#1#2{\epHtmlBare#1{#2}\egroup}
\def\epHtmlCitealpA#1[#2]{\csname @ifnextchar\endcsname[%
  {\epHtmlCitealpB{#1}[#2]}{\epHtmlCitealpO{#1}[#2]}}
\def\epHtmlCitealpO#1[#2]#3{\epHtmlBare#1[#2]{#3}\egroup}
\def\epHtmlCitealpB#1[#2][#3]#4{\epHtmlBare#1[#2][#3]{#4}\egroup}
\let\citep\epHtmlCitepNew
\let\citealp\epHtmlCitealp

\title{Generative Artificial Intelligence}
\author{Raphaël Millière}\affil{University of Oxford}
\author{Cameron Buckner}\affil{University of Florida}

\begin{abstract}
This Element offers a philosophical analysis of generative artificial intelligence, with a focus on language models and their variants. Rather than meeting these systems with uncritical enthusiasm or blanket dismissal, we evaluate them against explicit criteria, drawing on three sources of evidence: facts about how generative models are built and trained, behavioral evidence about what they can and cannot do across tasks, and mechanistic evidence about the internal causal structures that produce their outputs. After introducing the technical foundations of deep learning and the transformer architecture, we distinguish rote memorization from local and broad generalization and examine the limits of purely behavioral evaluation. We then turn to mechanistic interpretability, drawing on philosophical work on levels of analysis, representation, and causal abstraction, and ask what this evidence implies for meaning and reference, world models and grounding, reasoning, agency, and consciousness.
\end{abstract}

\preprintnotice{Penultimate version. To appear in the Cambridge Elements in Philosophy of Mind series, Cambridge University Press.}
\copyrightline{\textcopyright{} Raphaël Millière and Cameron Buckner, 2026}

\begin{document}
\frontmatter
\maketitle
\tableofcontents
\mainmatter

\section{The Generative Turn in AI}
\label{sec:generative-turn}
\openingnote{We thank Keith Frankish for his guidance and patience as series editor, two anonymous referees for detailed and constructive reports, and the Cambridge University Press editorial team. We are grateful to the seven-year-old child of one of the authors for the drawing in Figure~\ref{fig:pelican-bicycle}c. Parts of this Element grew out of our two-part survey \emph{A Philosophical Introduction to Language Models} \citep{millierePhilosophicalIntroductionLanguage2024a,millierePhilosophicalIntroductionLanguage2024}, and some passages are adapted from our \emph{Philosophy Compass} article \citep{millierePhilosophyLanguageModels2026}. Raphaël Millière's work on this Element was supported by an AI2050 Early Career Fellowship from Schmidt Sciences.}

\subsection{Introduction to Generative Artificial Intelligence}
\label{sec:introduction}

Artificial intelligence research aims to create computational systems that can solve problems which, prior to their creation, required biological (especially human) intelligence. The project goes back to Alan Turing's work in the 1940s and, in its modern form, to the 1956 Dartmouth workshop that established AI as a field. The workshop's proposal set out ambitious goals: ``to make machines use language, form abstractions and concepts, solve kinds of problems now reserved for humans, and improve themselves'' \citep{McCarthyMinskyRochesterShannon2006DartmouthProposal}. Research toward these goals has progressed unevenly, with several major setbacks along the way; in the past decade, however, it has arguably advanced further than ever before. Critics question whether these results reflect actual progress toward the Dartmouth ambitions, or merely a brute-force approach that approximates human behavior ever more closely through mechanisms that are both unlike our own and more brittle (we return to this view in Section~\ref{sec:local-generalization}).

These advances have largely come out of the area of computer science known as \textit{machine learning}. There are two main types of machine learning methods: \textit{discriminative methods} learn to assign predetermined labels to inputs (e.g., classifying emails as spam or not), whereas \textit{generative methods} learn to produce new outputs that resemble their training data, such as text and images. This Element examines the philosophical implications of recent progress in machine learning, focusing on generative methods that have driven many of the most remarkable advances in AI: from the language models behind chatbots such as ChatGPT to systems that generate images, video, and audio.

Our guiding question is how far contemporary generative models take us toward the original ambitions of AI: whether they are intelligent in the sense the field has aimed at, and which philosophical lessons we should and should not draw from their performance. These advancements are often met with uncritical enthusiasm or blanket dismissal; instead, we evaluate them against explicit criteria, drawing on three sources of evidence: facts about how generative models are built and trained, behavioral evidence about what they can and cannot do across tasks and environments, and mechanistic evidence about the internal causal structures that produce their outputs.

The Element follows this order of exposition. The rest of this section explains what these systems are and how they are built and trained. Section~\ref{sec:generalization} then ties the question of whether these systems represent progress toward the core goals of AI to how well their solutions generalize. An intelligent system should not merely memorize solutions to problems it has seen in training, but learn enough of a problem's structure to draw correct inferences in new situations. Generalization, in turn, raises questions about representation: what (if anything) these systems learn about the structure of the world, and in what sense their internal states can be said to encode it. Section~\ref{sec:interpretability} focuses on interpretability methods, which involve probing and manipulating a model's internal states to discover what it has learned, and can therefore provide stronger evidence about internal representations and computations. Section~\ref{sec:implications} asks whether this progress answers longstanding philosophical challenges to the idea that artificial neural networks can implement human-level intelligence. Can current approaches produce systems that understand the meaning of language, represent the external world, reason like humans do, or even exhibit some form of agency and consciousness? Or do these goals require more fundamental breakthroughs? An extended edition of this Element, to appear online, develops several topics that space constraints force us to treat briefly here.

\subsection{Artificial Neural Networks: A Primer}
\label{sec:artificial-neural-networks}

From the start, some AI researchers hoped that machines might learn their competence instead of being programmed with it. Turing suggested that a system with the learning potential of a child might be easier to build than one programmed by hand with an adult's knowledge: ``something like a note-book as one buys it from the stationers. Rather little mechanism, and lots of blank sheets.'' When ``subjected to an appropriate course of education,'' such a system could come to match the adult mind \citep{turingComputingMachineryIntelligence1950}. This insight matured into the field of machine learning, the study of algorithms and systems that learn from data without being programmed with explicit knowledge and rules.

\begin{figure}[!t]
    \centering
    \includegraphics{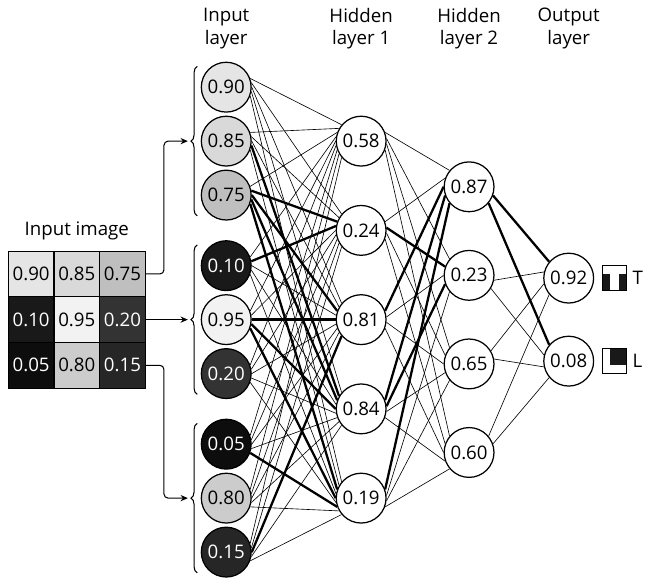}
    \caption{\textbf{A simple discriminative neural network classifying a 3\,\texttimes\,3 grayscale image as the letter T or the letter~L.} Each pixel value in the input image (0~=~black, 1~=~white) is mapped to the activation of one unit in the network's input layer. This network is ``fully connected,'' meaning that every unit in a layer is connected to every unit in the next layer. Thicker lines indicate connections with larger weights. The number inside each unit is its activation value (between 0 and 1). The activations of the output layer form a probability distribution over the two labels; here, the model predicts that the image is a T with 92\% probability and an L with 8\% probability. Real image classifiers work in the same way on photographs that contain millions of pixels.}
    \label{fig:ANN}
\end{figure}

Many researchers also hoped that progress might come from emulating, at some level of abstraction, how the brain processes information. The dominant approach in contemporary machine learning uses \emph{artificial neural networks} (ANNs), which are very loosely inspired by biological nervous systems (Figure~\ref{fig:ANN}). A neural network is a layered system for transforming an input (an image, say, or a sentence) into an output (a label, or a numerical estimate). Each layer contains many simple units that carry numerical \emph{activation values}. Units in one layer pass their activation values to units in the next layer through connections whose \emph{weights} determine how much each activation value counts. The \textit{input layer} encodes the input as numbers: in Figure~\ref{fig:ANN}, nine units, one per pixel of the $3\times3$ image. One or more intermediate (or ``hidden'') layers compute \emph{weighted sums} of the incoming activation values from the previous layer. They also typically apply a \emph{nonlinear} transformation to that weighted sum: roughly, a simple operation that modifies the value of the sum, for example by suppressing negative values or compressing very large ones. (Operations derived only from weighted sums are called \emph{linear}. A weighted sum of weighted sums is just another weighted sum, so without a nonlinear operation the whole network would compute the same thing as a single layer, no matter how many intermediate layers are stacked between the input and output layers.) Finally, the \textit{output layer} turns the final activations into a prediction, here the probability that the image shows the letter T rather than the letter L.

To say that the network \emph{learns} is to say that its weights (and other adjustable parameters) are tuned so that its outputs better fit the task, while its \emph{architecture}, the number and arrangement of its layers, units, and connections, stays fixed. This tuning process is guided by a rule, called the \emph{loss function}, that assigns a number to quantify how far the network's current answer is from what is considered a correct answer. For the image classifier shown in Figure~\ref{fig:ANN}, this corresponds roughly to how much probability it gave to the wrong letter. The training then gradually adjusts the network's parameters to make this loss small on average. In modern neural networks this process uses \emph{gradient descent}: it computes how a small change in each weight would change the loss (the ``gradient''), working backward from the output through the layers in a procedure called \emph{backpropagation} \citep{rumelhartParallelDistributedProcessing1987}. Every weight is then nudged in the direction that lowers the loss the fastest.

\begin{figure}[!t]
    \centering
    \includegraphics{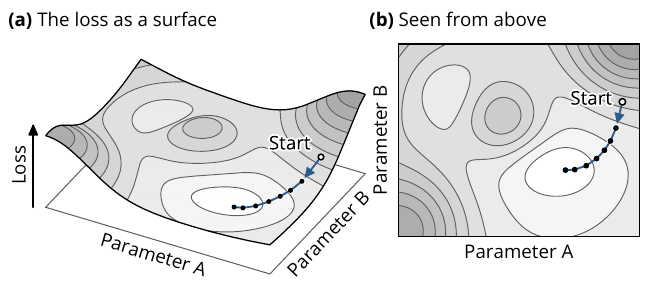}
    \caption{\textbf{A simplified loss landscape with two parameters.} Higher loss is depicted with darker shading. (a) The loss drawn as a 3D landscape where height represents the error for each setting of the two parameters. Gradient descent starts from a random setting and steps downhill into the deepest ``valley'' of the landscape. (b) The same landscape and path seen from above.}
    \label{fig:loss-landscape}
\end{figure}

\begin{boxedtext}{Loss Landscape and Gradient Descent}

\noindent It can be helpful to picture the learning problem as a terrain the model has to navigate, known as the \textit{loss landscape} (Figure~\ref{fig:loss-landscape}). Imagine a hiker standing on a mountain range at night. In this analogy, the hiker's coordinates (her latitude and longitude) stand for the values of the neural network's parameters, and her altitude stands for the \textit{loss}, or error. In other words, high altitude stands for poor performance (high error), and sea level corresponds to no error at all.

\medskip

\noindent The goal of training is to get the hiker down into a deep valley, where the loss is low. The starting point is itself arbitrary, since the network is initialized with random weights. We can therefore imagine that our hiker is airdropped at a random location in the landscape and must find her way down from there. In addition, she is in the dark because the loss can only be evaluated at the current parameter setting: she cannot see the lie of the land and instead must feel the slope under her feet.

\medskip

\noindent \textit{Gradient descent} is the hiker's strategy to get to the valley and repeats three steps:
\begin{enumerate}
    \item The hiker feels which direction slopes downward most steeply. In calculus, the slope of the terrain at a point is called its \textit{gradient}; strictly speaking, the gradient points \textit{up} the steepest incline, so the algorithm moves the opposite way, hence ``gradient descent.''
    \item The hiker takes a step in that direction. The size of the step is known as the \textit{learning rate} and needs to be adjusted carefully: if steps are too small the descent will take forever, but if they are too large the hiker may overshoot the valley and land higher up.
    \item The hiker updates her coordinates to the new location.
\end{enumerate}

\noindent When this loop is repeated millions of times, it moves the network's weights down the loss landscape until it settles in a valley of low error. Unlike this toy model, real neural networks must navigate a loss landscape that typically has billions of dimensions, one for each trainable parameter (for example, 175 billion for a language model like \mbox{GPT-3}; \citealp{brownLanguageModelsAre2020}).

\end{boxedtext}

\textit{Deep learning} is the subfield of machine learning that involves training neural networks with many hidden layers, or ``deep'' neural networks as opposed to ``shallow'' networks with one or a few. Instead of computing the output from the input in a single step, a deep network computes a sequence of intermediate activation values in its hidden layers, each transforming the one before.\footnote{Deep learning researchers often use the term ``representation'' liberally to refer to any activation pattern in some layer of a neural network that correlates with features of the input. This usage need not imply that those patterns of activation are representations in a stronger philosophical sense. We return to this more substantive notion in Sections~\ref{sec:semantic-interpretation} and \ref{sec:representation-world-models}.} This structure can enable hierarchical composition, in which earlier layers learn simple and local patterns while later layers reuse and recombine them into more abstract, task-relevant features. \citet{olahZoomIntroductionCircuits2020}, for example, found that the early layers of an image classifier respond to edges or curves, that later layers respond to parts of objects (such as dog heads or wheels), and that units further along combine such parts into detectors of whole objects (such as cars). As such, the depth of a network enables composition across layers that can make complex functions (input-output mappings) representable with far fewer units than a shallow network would need. When the hierarchy suits the task, representations in later layers can also become less sensitive to \textit{nuisance variation}, that is, changes to the raw input that do not affect what should be predicted, like a change in size or pose, or a small shift in position \citep{bucknerDeepLearningPhilosophical2019}.

Until recently, most neural networks were built for discriminative tasks. Given an input, such as an image represented as a grid of pixel values, the network is trained to assign it the correct label from a fixed set (Figure~\ref{fig:ANN}). Generative networks are trained on a different kind of task. Rather than labeling inputs, they learn about the structure of the training data, roughly in the sense of what typically occurs in the domain in question and in what variations, so that they can produce new, plausible examples drawn from the same statistical distribution. Large language models (LLMs), for example, are trained to predict the next element in a sequence (roughly, the next word) given the elements that come before it, and generate coherent text by repeating those predictions over and over. Image generation models may instead be trained to start from pure noise (i.e., an array of random pixel values) and remove the noise step by step until a coherent image emerges from that noise. For much of machine learning’s history, modeling complex data well enough to generate realistic and diverse outputs was considerably harder than classification; today, however, generative models are remarkably versatile and can themselves be used for classification (by generating labels) and many other tasks.

\begin{boxedtext}{Discriminative vs. Generative AI}

\noindent Discriminative and generative methods aim to model different probability distributions. Let $x$ stand for an input (e.g., an image or a text string) and $y$ for its target (e.g., a label such as ``cat'' or a score). A dataset consists of pairs $(x,y)$ sampled from the joint distribution of inputs and targets (i.e., how probable each pairing is).

\medskip

\noindent\emph{Discriminative models} are trained to predict $y$ from $x$. Formally, they aim to approximate the \emph{conditional} distribution $p(y|x)$ (the probability of $y$ given $x$), or how likely each possible target is for a given input. Discriminative training does not require the model to represent how inputs $x$ are generated, or how common different kinds of input are.

\medskip

\noindent\emph{Generative models} are trained to learn a distribution over the data themselves: either the marginal distribution $p(x)$, how the inputs are distributed; or the joint distribution $p(x,y)$, how inputs and targets covary. Generative models can also be used for prediction or classification because a joint distribution determines a conditional one, but their distinctive capability is the \textit{synthesis} of new data: having learned $p(x)$ (or $p(x,y)$), they can generate a new $x$ that resembles those in their training \mbox{distribution.}

\medskip

\noindent In practice, some discriminative models learn something about how inputs are generated in order to assign labels efficiently, and some architectures blur the line between discrimination and generation; but the distinction remains useful for understanding the families of architectures in use today.

\end{boxedtext}

\subsection{A Brief History of Language Models}
\label{sec:history-language-models}

Today's language models descend from a long tradition of probabilistic approaches to language modeling, including Claude Shannon's early approximations of English using letter and word statistics \citep{shannonMathematicalTheoryCommunication1948}. In this tradition, a language model assigns probabilities to sequences of linguistic units, typically by estimating the probability of each unit from a corpus given those that precede it. The \emph{n-gram} models long used in speech recognition \citep{jelinekStatisticalMethodsSpeech1998}, for example, approximate this probability by only looking at a fixed window of preceding words (e.g., the previous two words in a trigram model), and estimate the resulting conditional probabilities by counting how often each sequence occurs in the corpus. A related line of thought emerged in mid-twentieth-century linguistics with the so-called distributional hypothesis: Zellig Harris \citep{harrisDistributionalStructure1954} and J.~R. Firth argued that important aspects of a word's meaning can be inferred from its distributional properties, or the contexts in which it occurs. \citet{firthSynopsisLinguisticTheory1957} aptly summarized this idea with the slogan ``You shall know a word by the company it keeps!'' This idea motivates the empirical study of semantic relations through patterns of co-occurrence in large bodies of text. This ``distributional'' information can in turn be represented geometrically, by encoding words as vectors (ordered lists of numbers, which can be read as the coordinates of points) in a high-dimensional space in which proximity reflects similarities in their patterns of use.

\begin{figure}[!t]
    \centering
    \includegraphics{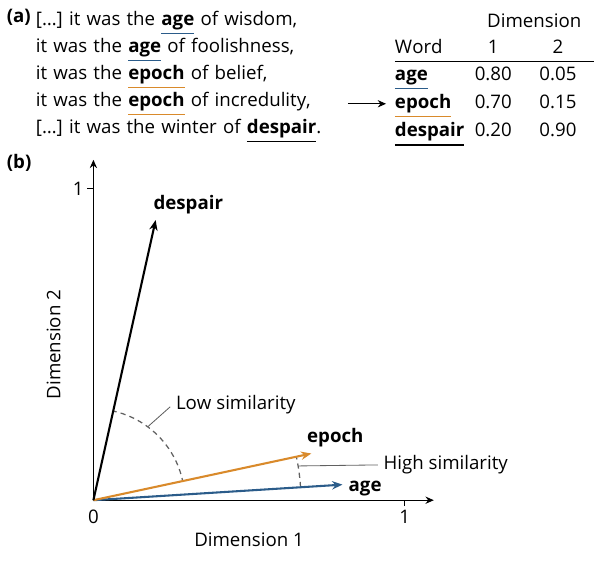}
    \caption{\textbf{Words as vectors.} In this toy example, each word is embedded as a two-dimensional vector. (a) Words from a text corpus are represented as vectors. (b) The same vectors drawn as arrows in a vector space. Similar words point in similar directions, as measured by cosine similarity between their vectors.}
    \label{fig:vector-space}
\end{figure}

These ideas became central to so-called ``word embedding'' models that learn a vector representation for each word in order to predict words from context. An influential early example was the neural probabilistic language model of \citet{bengioNeuralProbabilisticLanguage2000}, which learned a vector for each word together with a neural network that predicts the next word from the vectors of a fixed number of preceding words. Rather than treating words as discrete symbols, such models represent each word by a vector (or ``embedding'') that has a small number of dimensions relative to the vocabulary containing tens or hundreds of thousands of words (Figure~\ref{fig:vector-space}). Later work showed that these learned representations could exhibit interesting geometric regularities: in the vector space of word embedding models, some semantic and syntactic relations correspond to consistent offsets between vectors \citep{mikolovLinguisticRegularitiesContinuous2013}. The Word2Vec model of \citet{mikolovEfficientEstimationWord2013} made such representations much cheaper to learn at scale and demonstrated that many of these regularities could be recovered by simple vector arithmetic: the vector for $\text{king} - \text{man} + \text{woman}$ lies close to the vector for $\text{queen}$, for example, while $\text{walking} - \text{walked} + \text{swam}$ lies close to $\text{swimming}$.

\begin{boxedtext}{Vector Embeddings and Vector Spaces}
\noindent Neural networks typically represent data as \emph{vectors}, ordered lists of numbers such as $v = (v_1, v_2, \ldots, v_d)$; the activation values of the units in one layer, taken together, form such a vector. Geometrically, a vector gives the coordinates of a point in a $d$-dimensional \emph{vector space}. For $d=2$ the point can be drawn on a plane. In practice $d$ is often in the hundreds or thousands.

\medskip

An \emph{embedding} is a learned mapping from a data point, such as a word, to such a vector. Since embeddings are learned from data, items with similar features (words that appear in similar contexts, for example) are mapped to similar vectors. Once data points are embedded in the same space, they can be compared geometrically. The most common similarity measure is \emph{cosine similarity}, the extent to which two vectors point in the same direction. Word vectors with high cosine similarity belong to words the model treats as related (Figure~\ref{fig:vector-space}). Relations between words can also show up as consistent directions: the offset from ``man'' to ``woman'' is roughly the same as the offset from ``king'' to ``queen,'' which is why vector arithmetic can complete analogies in word embedding models ($\text{king} - \text{man} + \text{woman} \approx \text{queen}$).

\medskip

In most neural networks, the individual coordinates of the vector space rarely have interpretable meanings. Instead, as we shall see, information encoded by vectors is typically distributed across several coordinates. To understand what a vector represents, it is typically more useful to consider the overall geometry of the vector space: which vectors lie close to one another, and which directions correspond to meaningful differences between them.
\end{boxedtext}

Word embedding models were a turning point for natural language processing, but early models had three limitations. First, they assign a single static embedding to each word type, so they conflate the senses of polysemous and homonymous words. For example, an ambiguous word like ``bank'' receives the same vector whether it refers to the side of a river or to a financial institution. Second, they were shallow networks, which limited the relations between words they could model. Third, they were designed to represent single words and did not handle the composite meanings of phrases, sentences, and paragraphs. One can average the embeddings of a sentence's words to get a sentence vector, but this discards the compositional structure carried by word order, reducing the sentence to a ``bag of words'': ``a law book'' and ``a book law,'' for example, would get the same averaged vector.

These shortcomings motivated a shift from static word vectors to models that compute a representation of each word in context. The first were built on an older architecture, the recurrent neural network (RNN), and its variants, the long short-term memory (LSTM) \citep{hochreiterLongShortTermMemory1997} and the gated recurrent unit (GRU) \citep{choLearningPhraseRepresentations2014}. These architectures take a sequence of word vectors as input and process them one at a time, carrying forward a memory-like state such that earlier words can influence how later ones are processed. However, they are relatively slow to train and struggle with long sequences of text. A newer architecture called the transformer \citep{vaswaniAttentionAllYou2017} addressed both problems, and modern LLMs are built on it.

Transformers differ from RNNs and their variants in two important ways. First, during training, they can process all the tokens in an input sequence (the word-like units into which text is split before processing; see the box on tokenization below) at the same time, rather than processing them one by one. This makes training much easier to parallelize, and therefore more efficient. Second, a mechanism known as \emph{self-attention} lets the model draw on different parts of the sequence when processing each element. When processing the word ``it'' in ``The cat chased the mouse until it escaped,'' for example, the model can use information from earlier words (including ``cat'' and ``mouse''). This means a transformer does not have to carry information through a recurrent state as it processes a sequence item by item, making it easier for it to use information from distant parts of the sequence, which is particularly useful for long inputs.\footnote{For the full explanation, which concerns the bottlenecks through which earlier architectures had to pass all contextual dependencies, see \citealp{jurafskySpeechLanguageProcessing2025}.} These advantages hold only within a fixed maximum sequence length, known as the \emph{context window}; a longer input sequence must be truncated or split. This limit is due in part to the fact that doubling the length of a sequence fed to a transformer roughly quadruples the computation required by its self-attention layers.

\begin{figure}[!tp]
    \centering
    \includegraphics{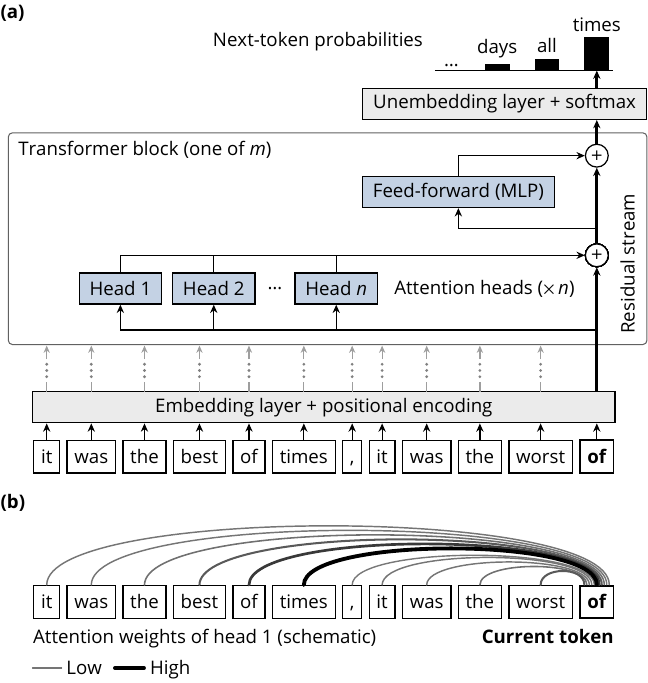}
    \caption{\textbf{Transformer architecture and self-attention.} (a) Each token in the input sequence is encoded as a vector that is progressively updated as it passes through a stack of layers or \emph{transformer blocks}, each containing a self-attention component and a fully connected network (or MLP) that update the vector at each token position. The vector carried from one layer to the next, accumulating these changes, is called the \emph{residual stream}. One block is shown in detail for the final token (bold); the corresponding vectors at the other token positions are truncated for clarity. After the final block, the \emph{unembedding layer} converts the final vector into scores for possible next tokens, and a softmax function converts these scores into probabilities. (b) Schematic attention weights for one self-attention head (one of several attention mechanisms that run side by side in each block) when processing the current token ``of.'' Arcs connect it to the tokens it attends to, with thicker arcs indicating greater weight; here, the greatest weights fall on the earlier ``times'' and ``of.'' Unlike the fixed weights in Figure~\ref{fig:ANN}, these attention weights are computed anew for each input.}

    \label{fig:transformer}
\end{figure}

\begin{boxedtext}{Transformer Architecture}
The transformer, introduced by \citet{vaswaniAttentionAllYou2017} for machine translation, is the foundation of modern LLMs and is also prominent in image and video generation. It processes the entire input sequence at once. When the model generates text it still produces output tokens one at a time (the autoregressive procedure described below), but each pass of the input through the network, or \emph{forward pass}, can access the whole context in parallel. Figure~\ref{fig:transformer} gives a simplified illustration of the architecture used in LLMs.

\emph{(a) Information flow}\par\nobreak

The model reads a sequence of tokens (bottom) and predicts the next token (top). The signal passes through three stages:

\begin{enumerate}
    \item The \textit{embedding layer} converts each token from the input sequence into a vector. Since the network processes all tokens in parallel, it cannot by itself tell the sequence ``Alice loves Bob'' apart from ``Bob loves Alice.'' To address this, \textit{positional encodings} are added to the initial token vectors to inject information about word order.
    \item The vector for each token position in the input sequence is processed through a stack of transformer blocks. Each transformer block reads from the vector and adds its output back to it. The ``running'' vector at each token position, which gets gradually updated by each transformer block, is called the \emph{residual stream} \citep{elhage2021mathematical}.  Each transformer block has two components:
    \begin{itemize}
        \item \emph{Multi-head self-attention} is the mechanism through which information can flow across token positions. At each token position, the model computes the relevance of the earlier tokens and uses the resulting scores to pull a mixture of information from those tokens into the current token's vector. Each mechanism that does this is called a \textit{self-attention head}. Several heads run side by side in each block (hence \textit{multi-head}). All attention heads read the same context, but each head learns its own way of deciding what is relevant to the current token and what to extract from other tokens. As a result, different attention heads can specialize in different kinds of syntactic or semantic dependencies between tokens. Their contributions are then combined into a single update to each token's vector.
        \item The \emph{feed-forward component}, a fully connected network like the one in Figure~\ref{fig:ANN}, also known as a multilayer perceptron (MLP), processes each token's vector \textit{independently}. If self-attention is how tokens exchange information across token positions, the MLP is how each token's own representation gets refined.
    \end{itemize}
    \item After the final transformer block, each position's vector is passed through an \textit{unembedding layer} which produces one score per token in the vocabulary (via a weighted sum). A normalization step called the \textit{softmax} then converts these scores into probabilities. During generation, the model uses the probabilities at the final token position in the input sequence to choose the next token to continue the sequence (in the figure, predicting ``times'').
\end{enumerate}

\emph{(b) Self-attention}\par\nobreak

A single self-attention head updates the representation at each token position by combining information from earlier token positions. This involves two steps:

\begin{itemize}
    \item \emph{Deciding where to look} (information routing). For the current token, the attention head assigns a relevance score to every earlier token in the input sequence. A softmax function converts these scores into \textit{attention weights} that add up to one, so the head must divide a fixed amount of attention among the earlier tokens.
    \item \emph{Deciding what to move} (information transfer). Each earlier token in the input sequence is first processed through a learned linear transformation that selects and reshapes the kind of information the attention head can extract from it. The head then computes a weighted sum of these transformed signals, and adds the result back into the current token's vector (i.e., the residual stream).
\end{itemize}

In the example shown, the token ``of'' places most weight on the earlier tokens ``times'' and ``of,'' which helps the model continue the parallel structure of ``best of times \dots{} worst of \dots''.

\end{boxedtext}

LLMs are trained in two phases, \emph{pre-training} and \emph{post-training}, which differ in learning objective and in the data that provide the training signal. In pre-training, the model is trained on vast amounts of text from books, news articles, web pages, and computer code. The text is first \emph{tokenized}, or converted into discrete tokens. The model is then repeatedly shown sequences of tokens from the training data and asked to predict the next token. If we write the tokens as $x_1, x_2, \ldots\,$, then after seeing the first $t$ tokens, which we write $x_{1:t}$, the model outputs a probability distribution over its vocabulary for the next token $x_{t+1}$. Its parameters are then updated so that, in similar contexts, it will assign higher probability to the token that actually occurred. This learning objective is known as \emph{next-token prediction}, which is an instance of ``self-supervised learning'': the training data provide their own targets (the token that follows each training sequence) without any need for humans to label the data by hand. This is what allows pre-training to scale to gigantic datasets including much of the open web.

Suppose, for example, that the model is given the token sequence \texttt{the cat is on the} and the next token in the dataset is \texttt{mat}. The lower the probability the model has assigned to \texttt{mat} as the next token in the sequence, the larger the penalty (or loss) it incurs. The model's parameters are initially set at random, such that its initial predictions are no better than chance. Over many training steps, gradient descent makes small adjustments that tend to reduce these penalties across the entire training corpus. Repeating the process over trillions of next-token prediction targets results in what we call a \emph{base model}. Base models can often generate fluent text and respond sensibly to many prompts (the text given to the model as input), because they have picked up statistical patterns in language: spelling and syntax, regularities of style and discourse, and some associations that reflect facts in their training data. During ``inference,'' that is, when the trained model is used, the prompt provides the context $x_{1:t}$. The model selects a likely continuation token $x_{t+1}$, appends it to the context, and repeats the process on the extended sequence $x_{1:t+1}$, producing text (or code) that is statistically plausible given the prompt. This iterative procedure is known as \emph{autoregression}, since the model takes its own previous outputs as input to predict the next one.

\begin{boxedtext}{Vocabulary and Tokenization}

\noindent Language models process discrete units called \textit{tokens}, which need not map onto whole words or individual characters. The model's \emph{vocabulary} is its fixed list of allowed tokens, each paired with an integer called a \emph{token ID}. \emph{Tokenization} is the procedure that splits a text string into tokens from the vocabulary and maps each to its ID, so that a language model can process it.

\medskip

Suppose a tokenizer's vocabulary contains tokens like \texttt{the}, \texttt{\textvisiblespace cat} (where \textvisiblespace{} marks a preceding space), \texttt{\textvisiblespace is}, and \texttt{\textvisiblespace on}, each with a token ID. Then the text
\[
\texttt{the cat is on the mat}
\]
might be tokenized as:
\begin{gather*}
\texttt{the}\rightarrow 314,\quad
\texttt{\textvisiblespace cat}\rightarrow 9274,\quad
\texttt{\textvisiblespace is}\rightarrow 318,\\
\texttt{\textvisiblespace on}\rightarrow 389,\quad
\texttt{\textvisiblespace the}\rightarrow 262,\quad
\texttt{\textvisiblespace mat}\rightarrow 15623.
\end{gather*}
What the model's embedding layer receives is the integer sequence
\[
[314, 9274, 318, 389, 262, 15623].
\]
These token IDs are then mapped to vectors in a high-dimensional embedding space. Training and inference operate on these token embeddings rather than on the integers themselves: given the embeddings of the tokens in the sequence $x_{1:t}$, the model produces a probability distribution over the next token $x_{t+1}$.

\medskip

Modern tokenizers learn to merge frequent character sequences into larger chunks, so that common words are processed as single tokens while rare words are split into multiple tokens. For example, the tokenizer of \mbox{GPT-5} from OpenAI uses a vocabulary of about 200,000 tokens; it treats the word ``thinking'' as a single token, but splits ``philosophy'' into three tokens when the word begins a text: \texttt{ph}, \texttt{ilos}, and \texttt{ophy}.

\medskip

\noindent Because the model receives a word as a sequence of opaque token units (\texttt{ph}, \texttt{ilos}, \texttt{ophy}), each mapped to an embedding vector, rather than as a string of letters, it has no direct access to the spelling of the word. This helps explain why some language models can struggle with simple character-level tasks (``How many \texttt{r}'s are there in the word strawberry?''). It also bears on arithmetic tasks: \mbox{GPT-5}'s tokenizer splits \texttt{12345} into \texttt{123} and \texttt{45}, chunks that ignore place value.

\end{boxedtext}

Base models have no intrinsic preference for truthful, useful, or inoffensive completions. This is because the next-token prediction objective simply rewards predictive accuracy on the training distribution (i.e., generating plausible text from that distribution given the input), rather than the normative goals that humans may care about in deployed AI systems. A base model may therefore produce statements that are misleading, unsafe, or simply unhelpful, especially where the training data are of mixed quality. \emph{Post-training} refers to the training steps that follow pre-training and modify the base model so that it performs well in real applications, such as chatbots like ChatGPT.

A common first step in post-training is supervised \emph{fine-tuning}, further training of the base model on curated prompt-response pairs in which roles are designated for users and for an ``assistant'' that the system learns to emulate. The model is trained to map an instruction to a high-quality response written by humans, or generated by other language models and then checked for quality. This stage shapes model behavior to fit conversational conventions, such as following instructions and adopting a helpful tone. Most training protocols then further refine the system's behavior using \emph{preference-based optimization}, in which the model is trained on pairs or sets of responses ranked by human preference. One such method is reinforcement learning from human feedback or RLHF \citep{christianoDeepReinforcementLearning2017}. In RLHF, a separate \emph{reward model} is first trained to predict which of two model responses human raters would prefer. The model is then adjusted, by trial and error, to produce responses that the reward model scores highly (hence \emph{reinforcement learning}: behavior shaped by rewards for outcomes, not by labeled examples). Preference-based optimization methods like RLHF aim to align the model's behavior with normative criteria such as helpfulness, harmlessness, and honesty \citep[the ``HHH'' criteria,][]{askellGeneralLanguageAssistant2021}. Post-training also often includes reinforcement learning on tasks whose answers can be checked automatically, such as mathematics, programming, or using computers; this additional step rewards correct solutions rather than agreement with human preferences (we return to this in Section~\ref{sec:reasoning}).

\subsection{Generative AI Beyond Text}
\label{sec:generative-ai-beyond-text}

The generative turn in AI is not limited to language. Generative models can also produce or modify images, audio, video, structured scientific objects such as molecules and proteins, and even sequences of actions for controlling robots. Many AI systems are now \emph{multimodal}, able to handle more than one kind of data.

Describing a model as ``multimodal'' can mean a few different things. The first concerns what goes in and what comes out. Some systems process non-text inputs and produce text, as in speech recognition and image captioning. Others process text inputs and produce images, video, or audio. Others still can process mixed inputs, such as a text prompt with an image, and produce either text (an answer to a question about the image) or a non-text output (an edited version of the image). Since later philosophical questions turn on which of these capacities a system has, it is helpful to keep this distinction between input and output modalities in mind.

A second distinction concerns how systems represent non-text data internally. Written text is discrete: it can be broken into a sequence of tokens from a fixed vocabulary. Images and sounds, by contrast, are continuous and high-dimensional. A $512 \times 512$ color photograph, for example, is a grid of 786,432 correlated numbers, three numbers for red, green, and blue channels for each pixel. (Even if each whole pixel were treated as a discrete token, that low-resolution photograph would be encoded as a sequence of 262,144 tokens, nearly as many as it would take to encode the entire text of \textit{Moby-Dick}!) These differences affect what should count as one ``unit'' of output, which built-in assumptions about the data (known as \emph{inductive biases}) will help a model learn, and which training objectives will be stable and efficient. Some systems \emph{discretize} images or audio, converting them into sequences of discrete tokens, which a model can process much as a language model processes text. Others compress the data into a \emph{continuous} representation that is easier to model than the raw signal; the model generates in that compressed space, and a decoder turns its output back into pixels or a waveform. Continuous representations are often preferred when an efficient discretization of the input would lose detail that people can see or hear.

A third distinction regards how outputs are generated. A language model, as we saw in Section~\ref{sec:history-language-models}, typically generates text \emph{autoregressively}: given a sequence of tokens, it selects a likely next token, appends it to the sequence, and repeats. For images, audio, and video, a widely used alternative is \emph{diffusion} \citep{hoDenoisingDiffusionProbabilistic2020}. Generation starts from pure noise and repeatedly applies a learned denoising step until a coherent sample emerges (see the box below).\footnote{How a model generates (by autoregression or diffusion) is a separate matter from its network architecture. Transformers do autoregression in language models, but they are also used for diffusion, in the ``diffusion transformers'' now behind many image and video generators. Knowing that a model is a transformer therefore does not tell us how it generates. Nor does knowing that a model uses diffusion tell us whether its denoising network is a transformer.}

The last distinction concerns how multimodality is implemented at the system level. In \emph{modular} systems, different modalities are handled by specialized components wired together. In \emph{natively multimodal} systems, a single model is trained from the start to process several modalities directly, in one shared vector space. A native design promises closer integration across modalities, but these models are often harder to train and to update, since a change to the shared parameters can affect several modalities at once. Modular systems are easier to build and maintain, but information can get lost at the interface between two components. Many deployed AI systems, including chatbots like ChatGPT and robots, are assemblies of components rather than a single model. Vision-language models, which can receive both images and text as input and, like LLMs, generate text, often connect a separately trained image encoder to a language model through a learned interface. Likewise, models that can generate images from a text prompt typically use a text encoder separately trained to match images with their captions; this encoder can then convert text prompts into vectors used to steer the image generation process. Claims about what ``the model'' represents should therefore be interpreted relative to this division of labor.

\begin{boxedtext}{Diffusion Models}
The idea behind diffusion models is that learning to remove noise from a corrupted input is enough to learn to generate continuous data. Write $x_0$ for a training image, say a photograph of a dog. During training, random noise is added to this image in small steps, resulting in noisier and noisier versions $x_1, \ldots, x_T$; by the last step, almost nothing of the initial dog is left. A model is then trained to predict, from a noisy version $x_t$, the clean image $x_0$ (or, equivalently, the added noise, which can then be subtracted). After training, the process is run backward: generation starts from random noise and applies the learned denoising operation repeatedly, until an intelligible image emerges from the noise. Diffusion models tend to be stable to train, since each training step involves a simple prediction problem. And since generation proceeds through many incremental steps, they are easy to condition. At each denoising step the model can be guided by additional information (such as a text prompt) toward the desired content.
\end{boxedtext}

\subsection{Summary}
\label{sec:ch1-summary}

A model's architecture, learning objective, and training data constrain what it can learn, but they do not tell us what it is capable of, as the successes and failures that often surprise the engineers who build these systems attest. In Section~\ref{sec:generalization}, we therefore turn from architecture to behavior: how to test these models across tasks, and how to distinguish memorization from generalization.

\section{Generation and Generalization}
\label{sec:generalization}

The generative AI systems described in Section~\ref{sec:generative-turn} generate text, images, audio, and video. However, the ability to generate seemingly novel outputs does not by itself indicate an ability to \emph{generalize} far beyond the training data. Flexible adaptation to unfamiliar environments and novel problems is characteristic of intelligence in humans and many other animals. We should therefore distinguish between the capacity to generate outputs that superficially resemble content produced by humans and the capacity to handle new situations with this kind of flexibility.

In machine learning, generalization is a model's ability to perform well on new data after training on a particular set of examples. A spam filter trained on a thousand labeled emails generalizes if it correctly flags a spam email it has never seen before. One might think that generation entails generalization, since every output of a generative model is by definition a ``new'' sample. But seemingly novel outputs could in principle be regurgitated from the model's training data, or merely recombine patterns found in those data, such that the model still fails on inputs that differ significantly from the data on which it was trained. In fact, it is helpful to think of generalization as a spectrum, with rote memorization at one end and the flexible generalization characteristic of human cognition at the other. In this section, we move along this spectrum, from memorization to increasingly demanding forms of generalization, and ask how far behavioral evidence alone can tell us where current models sit on it.

\subsection{Rote Memorization}
\label{sec:rote-memorization}

At the bottom of the scale lies what we might call the ``degree zero'' of generalization: rote memorization, or table lookup. The paradigmatic example is the fictional machine from \cite{blockPsychologismBehaviorism1981}, since known as the ``Blockhead.'' The Blockhead stores an exhaustive database of all possible intelligent conversational exchanges up to a certain length. Given a sentence, it finds the stored conversations that begin with it, picks one at random, and replies with that conversation's second sentence; as the exchange continues, it narrows its search to the stored conversations that match everything said so far.

\enlargethispage{\baselineskip}Block argues that such a machine, however well it converses, would not be intelligent, and that all the intelligence it displays would be its programmers'. It would lack the rich internal information processing that underlies the generality and flexibility of cognition, since it could only compute basic lookup operations in an enormous but fixed table. The thought experiment provides a null hypothesis for contemporary generative AI, and particularly LLMs. When an LLM produces fluent text that appears to reflect intelligent capacities such as reasoning, creativity, or understanding, we can treat the worry that it is in fact an unintelligent, inefficient Blockhead (a giant lookup table that regurgitates samples from its training data) as the null hypothesis, and survey the empirical evidence that can be mustered to falsify that hypothesis.

Of course, LLMs are not Blockheads in a literal sense; they contain no database of all possible conversations. They are, however, trained to predict the next token in a giant corpus of text and, in doing so, learn which sequences of words commonly follow others in that corpus. Critics have accordingly pointed to a functional similarity with a lookup table \citep{kambhampatiCanLargeLanguage2024}. In its strongest form, this null hypothesis attributes the seemingly intelligent behavior of LLMs entirely to the humans who produced the training data they regurgitate, rather than to any competence of the model itself.\footnote{\citet{benderDangersStochasticParrots2021} coined the influential metaphor of ``stochastic parrots'', which is often read as implying that LLMs only reproduce memorized strings. This reading is arguably encouraged by the colloquial sense of ``parroting'', but the authors frame their view as follows: ``Contrary to how it may seem when we observe its output, [a language model] is a system for haphazardly stitching together sequences of linguistic forms it has observed in its vast training data, according to probabilistic information about how they combine, but without any reference to meaning: a stochastic parrot'' (pp.~616--617). This does not entail that LLMs only regurgitate training samples verbatim, but only that they recombine patterns from their training data according to a learned probabilistic distribution. The actual import of this critique is that the outputs of LLMs sound plausible but are intrinsically meaningless and potentially misleading or biased. See Section~\ref{sec:meaning-reference} on meaning and reference in LLMs.}

LLMs do memorize an enormous number of sequences from their training data, and larger models memorize more \citep{carliniQuantifyingMemorizationNeural2023}. Not all memorization is equally concerning, however; for example, recalling widely known information is often useful and appropriate. \citet{zhangCounterfactualMemorizationNeural2023} define \emph{counterfactual memorization} as how much a model's prediction on a particular text would change if that text were excluded from training. For example, the sentence ``Paris is the capital of France'' occurs across many documents, so removing only a single instance of it would have little to no effect on the model's predictions about ``Paris is the capital of \_\_''. A specific person's phone number, by contrast, might only occur once in the training data. As one would expect, counterfactual memorization falls as the number of duplicates in the training data rises \citep{zhangCounterfactualMemorizationNeural2023}, whereas other metrics based on verbatim regurgitation rise with duplication \citep{carliniQuantifyingMemorizationNeural2023}. This is a useful distinction to quantify the memorization of rare sequences, the kind that raises privacy concerns and sharpens the question of what language models ``know'' as opposed to what they literally memorize.

\enlargethispage{\baselineskip}Generative models, particularly those with very many trainable parameters, do end up memorizing a nontrivial amount of their training data. To an extent this is expected and useful. Language and code contain many formulaic or statistically frequent sequences that are often repeated (many of which occur in this very Element!) and it is also useful for a language model to be able to retrieve as much factual knowledge as possible on various topics. Consistent with this, LLMs appear to rely on memorization selectively: heavily for knowledge-intensive tasks such as factual question answering, and much less for mathematical reasoning or translation \citep{wangGeneralizationVsMemorization2025}.

\subsection{Local Generalization}
\label{sec:local-generalization}

The first step beyond memorization is the ability to handle new inputs drawn from the same statistical distribution as the training data. This is the standard regime of machine learning evaluation, in which we ask whether the model can apply what it learned to new but similar inputs. Following \citet{cholletMeasureIntelligence2019}, we call this \emph{local generalization}.

It is useful to view machine learning as learning a function from data. As we saw in Section~\ref{sec:generative-turn}, a neural network has adjustable parameters that are updated during training. Together they define the function the model computes. As the model is shown training examples, it tunes its parameters so that the function's output gets closer to the outcomes specified by the learning objective (in the case of LLM pre-training, that objective is next-token prediction). As such, we can see the goal of model training as learning a function that fits the training examples yet \textit{also} generalizes to unseen data.

\begin{figure}[t]
    \centering
    \includegraphics{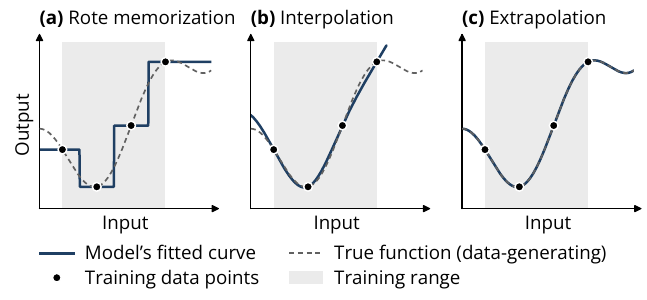}
    \caption{\textbf{What do models learn?} Three models fitted to the same four training points (dots) sampled from the true function (dashed). (a) A lookup table returns, for any input, the value stored for the nearest training point, and so is wrong both between and beyond the points. (b) A smooth fit roughly matches the true function within the shaded training range, but fails when it has to extrapolate beyond it. (c) An ideal model recovers the true underlying function, such that its curve coincides with the dashed line even beyond the training range.}
    \label{fig:generalization-modes}
\end{figure}

Figure~\ref{fig:generalization-modes} illustrates this for a toy regression task, in which the model must learn a function $y = f(x)$ mapping each input $x$ to an output $y$. The dashed line represents the true function from which the data points (dots) included in the training data were sampled, and which the model should learn to approximate. A model that simply memorizes the training data like a lookup table would learn a step-like function: for any input, it would return the value stored for the nearest training point without tracking the underlying trend (Figure~\ref{fig:generalization-modes}a). A successful model, by contrast, learns to fit a smooth curve that captures that trend beyond the individual training points, which is why machine learning is often characterized as ``curve fitting.''

Local generalization occurs when a model fits a curve that approximates the data-generating function within the range of inputs covered by the training data (the shaded training range in the figure). It can then make sensible predictions for new inputs between known data points (Figure~\ref{fig:generalization-modes}b). The figure is a toy example: in real-world models, the curve need not pass exactly through every training data point, and inputs have many dimensions rather than one. The general idea is that the learned function varies smoothly enough that nearby inputs yield nearby outputs. This is what we call \emph{interpolation}: estimating a value that falls within the boundaries of a set of known data points. \emph{Extrapolation}, by contrast, involves estimating values outside those boundaries. This distinction can be defined more precisely using the geometric concept of a \emph{convex hull}, which refers to the smallest convex region that includes all the data points. In the one-dimensional case of Figure~\ref{fig:generalization-modes} this region is the interval shaded in gray. For inputs with two dimensions, one can imagine the convex hull as the shape formed by stretching a rubber band around pegs corresponding to the outermost data points. Predictions for inputs within this boundary can be made through interpolation, while inputs outside it force the model to extrapolate. A model that has recovered the true underlying function of the data can extrapolate successfully (Figure~\ref{fig:generalization-modes}c), but a model can also appear competent for inputs that fall within the range of its training data (where it is interpolating) yet fail when it has to extrapolate beyond it.

The curve-fitting analogy extends to generative models of text or images. Instead of learning a function that maps an input to a single output, these models learn the probability distribution of the training data, and they generate new, plausible examples by sampling from that learned distribution. For example, given a sequence of text, a language model outputs a probability distribution over the next token, from which we then sample the token that is actually generated. Writing down a distribution over high-resolution images, by contrast, would be intractable. Diffusion-based image generation models, for example, learn a procedure (iteratively removing noise from a random image) that approximately draws one sample from the distribution of images matching the text prompt.

\begin{figure}[tp]
    \centering
    \includegraphics{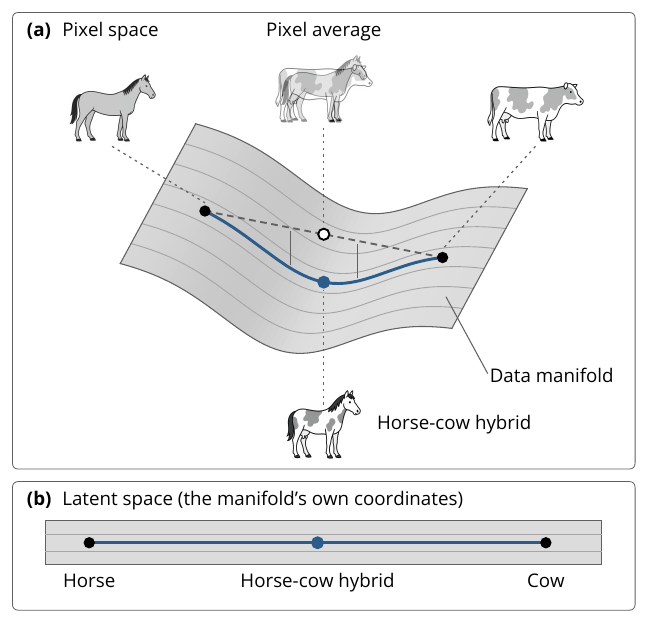}
    \caption{\textbf{Interpolation on a learned data manifold.} (a) A simplified three-dimensional view of pixel space (which is actually very high-dimensional). According to the manifold hypothesis, natural images in that space tend to lie on a lower-dimensional manifold, here represented as a curved sheet. The straight line from the horse to the cow (dashed, with hairlines marking its height above the sheet) crosses the valley through pixel space outside the manifold; its midpoint maps onto a pixel-by-pixel average of the two images that does not correspond to a meaningful category. By contrast, the path along the data manifold (solid line) passes through a semantically meaningful horse-cow hybrid. (b) Flattened out, the sheet is the model's latent space: there the same path along the manifold is a straight line and the hybrid lies between the horse and the cow. The hybrid falls outside the segment joining the two images in pixel space (extrapolation, by the convex-hull definition) but between them along the manifold, which the model's latent space tracks (interpolation).}
    \label{fig:interpolation}
\end{figure} 

In actual generative models, interpolation happens within a high-dimensional representation space (also called a latent space) that the model builds internally, which can be conceived roughly as an abstract map of the categories learned during training. In an image model's representation space, there might be a region for ``horse'' and another for ``cow.'' The model could then generate a horse-cow hybrid by interpolating between the two, even if it has never seen one (Figure~\ref{fig:interpolation}b). Likewise, a language model trained on legal documents and fantasy fiction could produce a credible contract for the acquisition of a dragon's lair by using internal representations that blend the statistical patterns of legal contracts with those of texts about dragons and lairs. These outputs would be novel, in the literal sense that no such text appears anywhere in the training data; yet they would remain closely tied to patterns from the training distribution, which is what makes them reachable by interpolation.

A prominent deflationary view holds that the apparent creativity, flexibility, and systematicity of generative models, including their success on complex reasoning tasks, can be explained (away) by this kind of interpolative pattern matching. On this view, generative models are curve fitters that learn a high-dimensional surface spanning a vast corpus, and generation amounts to following local statistical regularities on that surface. Outputs can be novel, but their novelty arises from interpolating between known patterns rather than from extrapolating in more principled ways, such as by applying abstract rules. Generative models, on this account, are not literal lookup tables but ``interpolative databases'' \citep{Patel2024CholletARC} that work through ``approximate retrieval'' \citep{kambhampatiCanLargeLanguage2024}. The view explains why these models need such vast quantities of training data to produce interesting and useful outputs, since additional data points straightforwardly improve the curve fit within the training range. As we shall see, it is also consistent with many observed failures of generative models on inputs far outside the distribution of their training data, that is, on tasks that require extrapolation.

In practice, however, the distinction between interpolative and extrapolative regimes becomes contentious for large generative models. The intuitive picture of interpolation, where a new input falls within a boundary ``stretched around'' the training data, works in low dimensions but breaks down in the high-dimensional spaces in which modern models operate, because of the ``curse of dimensionality.'' As the number of dimensions grows, the volume of the space grows exponentially and data points become extremely sparse in that space, so that even a large dataset represents a tiny sample of it. This means that for high-dimensional datasets, a new data point is very likely to lie \textit{outside} the convex hull of the training data \citep{balestrieroLearningHighDimension2021}. On the strict geometric definition, then, generative models would almost always be \emph{extrapolating}, even on inputs that seem familiar.

One way to redeem the intuitive notion of interpolation is to appeal to the \emph{manifold hypothesis} (see the box below). Although the space in which raw data are recorded (such as pixel values for images) has a very large number of dimensions, the data itself tends to be concentrated on a much lower-dimensional surface within that space. Successful models appear to learn that low-dimensional surface. Local generalization can thus be reframed as interpolation on learned low-dimensional manifolds. Projected onto these manifolds, most test samples (new inputs on which the model is evaluated) may fall within the convex hull of the training data, so that the model interpolates even in cases that are extrapolation in the original high-dimensional space \citep{bonnasse-gahotInterpolationExtrapolationLocal2022}. This may resolve the apparent tension with the curse of dimensionality. Generative models do technically extrapolate in the raw input space, but they may nonetheless interpolate within the learned representations that capture the data's structure.

\begin{boxedtext}{The Manifold Hypothesis}

A \mbox{$256\times256$} color image is a point in a space with $256\cdot256\cdot3 \approx 200{,}000$ coordinates, one per pixel color channel. If one were to sample pixel values at random in that space, the result would almost certainly look like noise rather than a meaningful image.

\medskip

The \emph{manifold hypothesis} is the idea that real-world data lies on, or very near, a much lower-dimensional curved surface within the input space, called a \emph{manifold}. A manifold is a space that locally looks like ordinary Euclidean space. For example, the Earth is spherical but it looks like a flat plane from our perspective.

\medskip

Studies in machine learning have found that input data, as well as the activations in the intermediate layers of artificial neural networks, occupy far fewer dimensions than the spaces in which they are represented \citep{ansuiniIntrinsicDimensionData2019,bonnasse-gahotInterpolationExtrapolationLocal2022}. The number of underlying degrees of freedom that control such data is its \emph{intrinsic dimensionality}. Take photographs for example. Plausible degrees of freedom might include which subject is shown, its pose, the lighting, the viewpoint, the background, etc. If you steered a photograph along one of these dimensions smoothly, the resulting image would tend to change in a meaningful way (e.g., with the subject rotating their head) rather than degenerating into noise.

\medskip

Many successful models can be understood as learning a \emph{coordinate system} for (an approximation to) this manifold: a latent space in which moving a short distance corresponds to a small change in the output that still makes sense (e.g., turning a face slightly to the left).

\end{boxedtext}

\subsection{Broad Generalization}
\label{sec:broad-generalization}

Local generalization is the capacity to handle new inputs that resemble training examples. Broad generalization, by contrast, is the capacity to handle new inputs that differ from those examples in significant ways, such that success requires more than just blending or recombining familiar patterns \citep[cf.][]{cholletMeasureIntelligence2019}. This might involve, for example, applying a learned rule in a new context (e.g., adding numbers in base 9 after learning arithmetic in base 10), or solving a problem whose structure is unlike anything seen during training. The distinction between local and broad generalization corresponds roughly to that between interpolation and extrapolation. As we have seen in the previous section, if the manifold hypothesis is right, this distinction survives in high-dimensional spaces, since on a learned manifold most new inputs may fall within the convex hull of the training data. This is a binary distinction: even on the manifold, any input falls either inside or outside the hull. This fails to capture the fact that an input inside the hull can still be far from every training example, and one just outside it can lie near a dense cluster of training examples. If generalization is a spectrum, it is helpful to think about \textit{how far} a new input lies from the training data.

In practice, generative models tend to perform more reliably when a test input is close to several training examples in the learned representation space, where they can match and blend known patterns (i.e., interpolate in a loose sense). Their performance tends to get worse as the distance from the training examples increases and more extrapolation is required. This would explain why models can handle some inputs that seem novel (those that happen to be close to the training distribution in latent space), but fail on simple variations that are too far from it.

We can elucidate this notion of distance in the language of probability distributions. The training data can be thought of as drawn from a distribution $P_{\mathrm{train}}$ and the test data (the new inputs on which we evaluate the model) from a distribution $P_{\mathrm{test}}$. In the standard evaluation setting, training and test examples are assumed to be \emph{independent and identically distributed} (i.i.d.). ``Independent'' means that drawing one example does not affect which others are drawn; ``identically distributed'' means, formally, that $P_{\mathrm{train}} = P_{\mathrm{test}}$. The test set is simply a different sample drawn from the same population that the model has not seen during training. If a model performs well on it, we can presume that it has learned the underlying patterns of that distribution, as opposed to \emph{overfitting} the training data (i.e., fitting the idiosyncrasies of the specific examples it was trained on). The hardest forms of generalization arise when the test scenarios differ systematically from the training environment. This is called a \emph{distributional shift}, where $P_{\mathrm{train}} \neq P_{\mathrm{test}}$. The nature and magnitude of the distributional shift between training and testing determine the significance and difficulty of the generalization challenge.

\begin{figure}[t]
    \centering

    \begin{subfigure}[t]{0.31\textwidth}
        \centering
        \includegraphics[width=\textwidth]{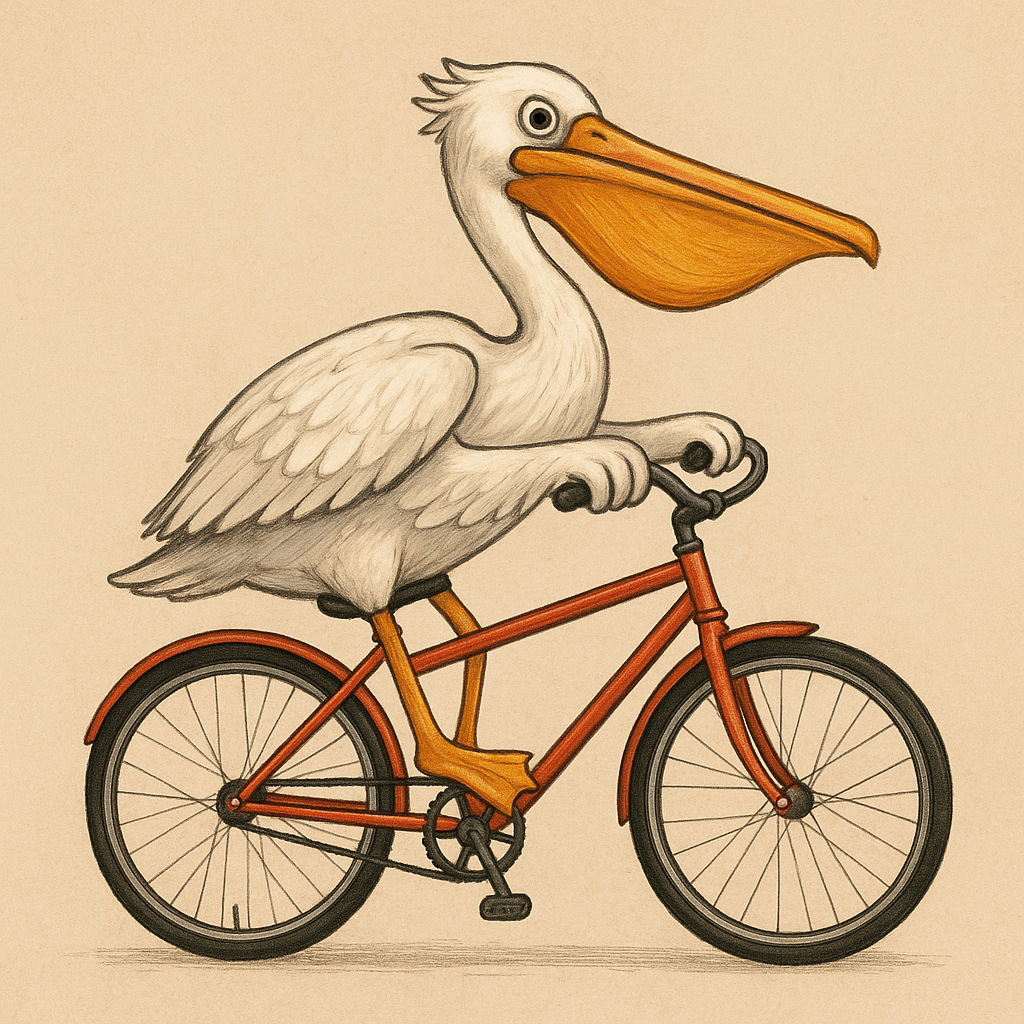}
        \caption{``A pelican riding a bicycle'' \\ (AI generated)}
        \label{fig:pelican-bicycle-a}
    \end{subfigure}\hfill
    \begin{subfigure}[t]{0.31\textwidth}
        \centering
        \includegraphics[width=\textwidth]{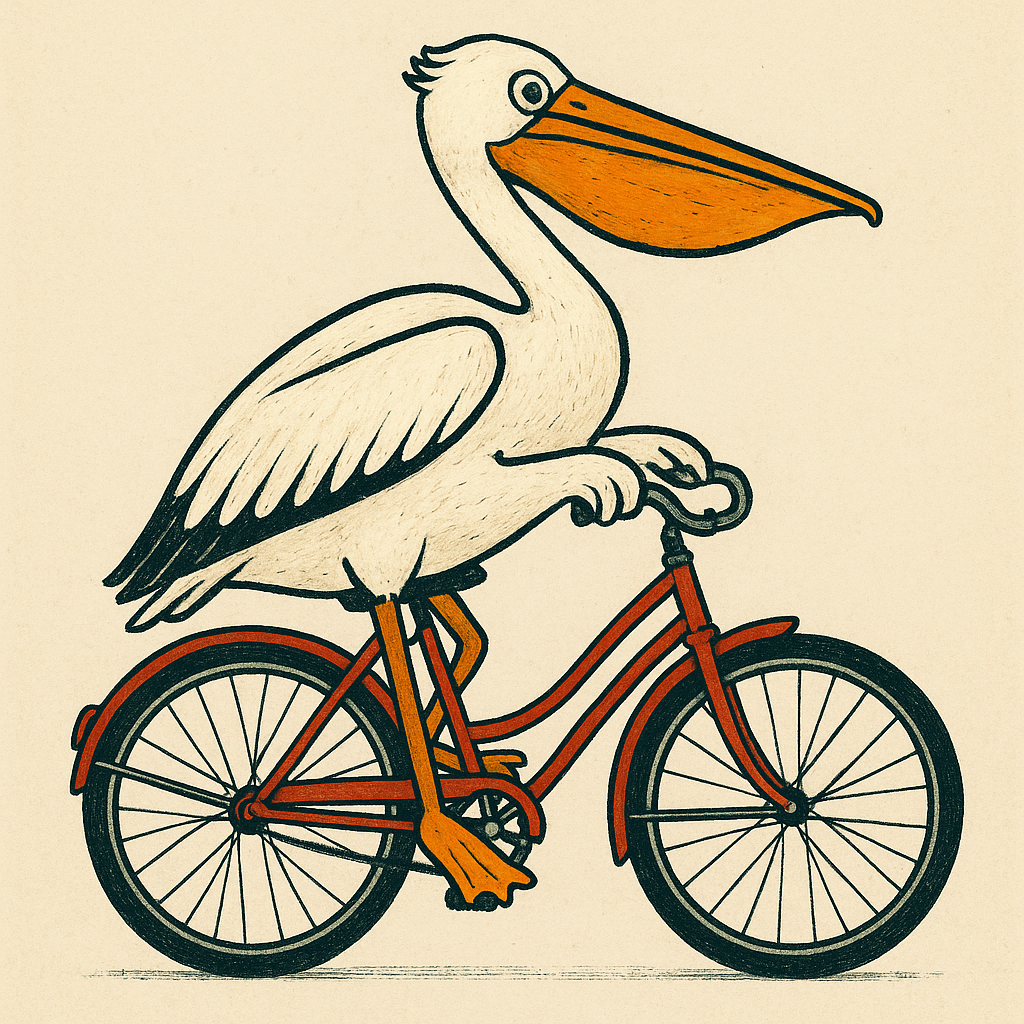}
        \caption{``A bicycle riding a pelican'' \\ (AI generated)}
        \label{fig:pelican-bicycle-b}
    \end{subfigure}\hfill
    \begin{subfigure}[t]{0.31\textwidth}
        \centering
        \includegraphics[width=\textwidth]{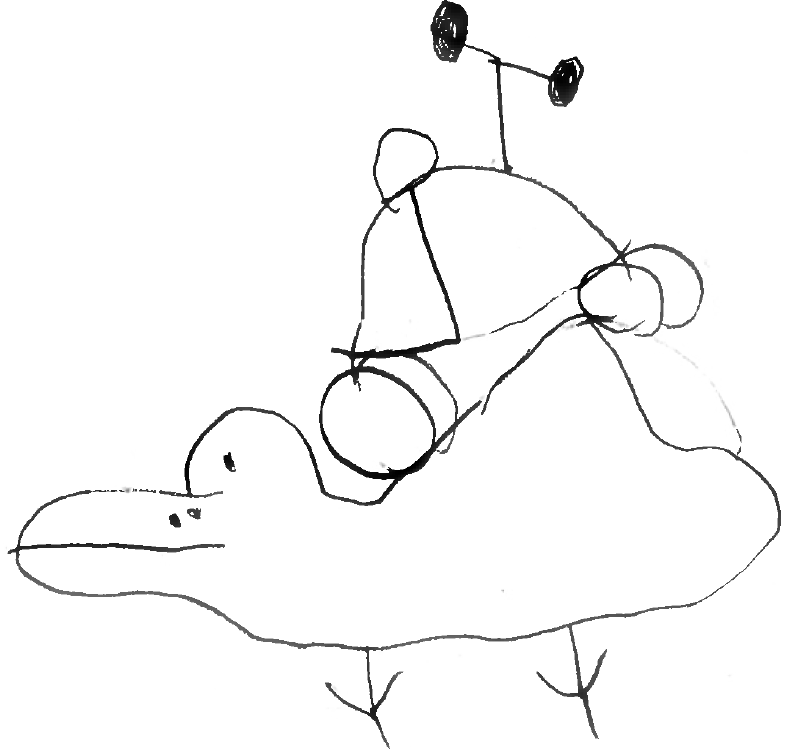}
        \caption{``A bicycle riding a pelican'' \\ (generated by a seven-year-old human)}
        \label{fig:pelican-bicycle-c}
    \end{subfigure}

    \vspace{8pt}
    \caption{\textbf{The limits of local generalization.} Outputs of OpenAI's text-to-image model gpt-image-1, tested in 2025, for the prompt ``A pelican riding a bicycle'' (a) and ``A bicycle riding a pelican'' (b). A seven-year-old child made a conceptually correct drawing for the inverted prompt on the first try (c).}
    \label{fig:pelican-bicycle}
\end{figure}

Figure~\ref{fig:pelican-bicycle} gives an intuitive example of the distinction. A text-to-image model correctly generated an image for the prompt ``A pelican riding a bicycle'' (Figure~\ref{fig:pelican-bicycle}a). This is arguably a form of local generalization: the training data may not contain images of this particular combination, but it does contain many images of (mostly human) agents riding bicycles. In our test, however, the model failed on the inverted prompt ``A bicycle riding a pelican,'' defaulting to the same common arrangement of an agent riding a vehicle (Figure~\ref{fig:pelican-bicycle}b). The seven-year-old child of one of the authors, in contrast, drew the absurd scene without difficulty when given the same prompt (Figure~\ref{fig:pelican-bicycle}c). In other words, the model seems to have latched onto a strong statistical correlation in its training data (agents ride vehicles, not the other way around), without learning the \textsc{riding} relation in a form abstract enough to extrapolate to inputs that violate the pattern. These are out-of-distribution inputs, that is, inputs subject to the kind of distributional shift just described.

\subsubsection{Methodological Challenges with Behavioral Evaluation}
\label{subsec:methodological-challenges}

Whether a model will generalize out-of-distribution is largely an empirical question that can only be settled after training, by testing how models perform on challenging tasks. Behavioral evaluation has a long history in AI. The Turing test, for example, purports to evaluate whether a system is intelligent through conversation alone, without access to its internal workings. Today researchers typically assess AI systems with \emph{benchmarks}, standardized tests designed to measure specific capabilities and to allow quantitative comparison across systems and over time.

When a model performs well on a benchmark designed to assess some capacity $\phi$, we might be tempted to conclude that it straightforwardly possesses $\phi$. In fact, several factors can defeat that inference. First, LLMs are trained on internet-scale datasets that may well include benchmark items, their solutions, or closely related material. This leakage of test data into training data, by chance or by design, is known as \emph{contamination}. Contamination allows models to achieve high scores through memorization or shallow interpolation, rather than by exercising the capacity the benchmark was designed to measure. This can be hard to avoid since simple variations of test items, such as paraphrases, can evade detection methods based on string matching \citep{yangRethinkingBenchmarkContamination2023}. \mbox{GPT-4}'s training data, for example, appears to have been contaminated with solutions from the competitive programming platform Codeforces, and the model performed considerably worse on problems released after its training cutoff (the date after which no new data entered its training set) than on earlier ones \citep{robertsDataContaminationLens2023}.

Second, competition on leaderboards incentivizes researchers to optimize models for benchmark scores rather than for the capacities the benchmarks are meant to measure. This is an instance of Goodhart's law: once a measure becomes a target, it ceases to be a good measure \citep{goodhart1975problems}. This kind of ``gaming'' can result in models that excel on a benchmark, yet lack the capacity it was designed to assess. Third, even without contamination or explicit optimization, models may achieve good performance by exploiting superficial regularities in the data. For example, natural language inference benchmarks are designed to evaluate a model's ability to determine whether a premise entails, contradicts, or is neutral with respect to a hypothesis sentence. \citet{mccoyRightWrongReasons2019} found that models' high scores on these benchmarks could be driven by shallow heuristics, such as relying on high lexical overlap between the premise and the hypothesis. On a modified benchmark that controls for these shortcuts, the models' performance plummeted, revealing that they were effectively ``right for the wrong reasons.''

This relates to the familiar distinction in cognitive science between \emph{performance} and \emph{competence} \citep{chomskyAspectsTheorySyntax1965}. Performance refers to behavior on a specific task, while competence refers to the underlying capacity that produces this behavior. The two can come apart in either direction. As we have just seen, a system may succeed on a task for the wrong reasons, without having the competence that the task was designed to assess. In human psychology, the distinction also cuts the other way. Performance failures are routinely discounted as evidence of lacking competence when they can be attributed to interfering factors: limits on working memory, attention, or motivation, or task demands unrelated to the target capacity. This double dissociation comes with a few caveats. First, some cognitive scientists question whether there is an absolute gap between performance and competence \citep{tomaselloConstructingLanguage2009}. Second, hypotheses about performance limitations need independent empirical support, lest they be invoked ad hoc to preserve a theory in the face of disconfirmation \citep{theakstonRolePerformanceLimitations2001}.

With that proviso, the dissociation between performance and competence can be applied to AI systems in both directions \citep{milliereAnthropocentricBiasLanguage2025}. Just as we should discount successes that stem from contamination or shortcuts, we should not conclude from failures alone that a model lacks a capacity. Some performance errors can be due to artifacts of the evaluation method \citep{firestonePerformanceVsCompetence2020}. For example, \citet{hu2024auxiliary} show that the format of an evaluation (e.g., whether the model has to produce an answer or choose among options) can lower measured performance independently of the capacity being assessed, especially in smaller models. In such cases, minor adjustments to the evaluation setting can bring out the missing performance, which suggests that the capacity was present but masked by the demands of the task.

Behavioral evidence, then, is generally \textit{defeasible}: performance on benchmarks, successful or not, underdetermines conclusions about competence. The problem is acute for claims of broad generalization in large generative models, which are trained on internet-scale datasets (in the case of LLMs, trillions of words). It is difficult to find a task guaranteed to be out of distribution for a model that may have encountered virtually every topic, problem, and question format during training. When such a model performs well on a new task, is that really evidence of broad generalization or just local generalization within an all-encompassing training distribution? What looks like flexible problem solving might be the recognition of a familiar problem in a new guise.

Researchers have two strategies for addressing this problem. The first is to design ``counterfactual'' tasks that resemble common tasks but introduce new variations the model is unlikely to have encountered in its training data. The second is to train models from scratch on controlled datasets, with a deliberate distributional shift between training and test data. Both aim to create conditions in which success cannot easily be attributed to memorization, contamination, or shortcuts, and failure is more likely to be due to a real limitation than to an auxiliary task demand.

\subsubsection{Generalization to Counterfactual Tasks}
\label{subsec:counterfactual-tasks}

The most straightforward way to test for broad generalization in trained models, such as LLMs, is to evaluate them on \emph{counterfactual tasks}. This involves taking a standard task on which models perform well and varying it in one of two ways: (1) a structurally similar but superficially different variation that the same general procedure could solve, or (2) a superficially similar but structurally different variation that requires a different procedure. Either variation should leave humans who can solve the original task largely unaffected, and a model capable of broad generalization should likewise be able to adapt. 

\looseness=-1 A simple example of the first type is arithmetic. Language models are trained on large quantities of text containing calculations in base 10, so a counterfactual test might ask them to add in base 9 or base 11 instead, where the rules of addition (carrying over, and so on) are the same but the thresholds and symbols differ. \citet{wuReasoningRecitingExploring2024} found that while LLMs such as \mbox{GPT-4} are nearly perfect at two-digit addition in base 10, their accuracy drops considerably in base 9. Simple comprehension checks suggest that \mbox{GPT-4} could parse the new rules but applied them far less reliably. Another example is analogical reasoning. \citet{lewisUsingCounterfactualTasks2024} tested language models on letter-string analogies such as ``If `abc' changes to `abd', what does `ijk' change to?'' (answer: `ijl'). Models like \mbox{GPT-4} do reasonably well on these problems with the standard alphabet. The counterfactual test was to present the same problems with a permuted alphabet (e.g., `a' followed by `z', `z' by `x', and so on), which leaves the abstract transformation unchanged. Human performance stayed high across alphabet variations, while the LLMs' performance fell sharply as the alphabet departed from the standard one. 

Variations of the second type can be even more revealing, since making a problem easier can cause a model to fail. \citet{malekFrontierLLMsStill2025} built a dataset of ``Unpuzzles'' by taking well-known, difficult logic puzzles and trivializing them, for example by stating the answer in the puzzle's first sentence. Models that solved the original puzzles often failed the trivial variations because they applied the memorized reasoning procedure of the original puzzle to the new one and ignored the trivial solution that was presented. Another example is the case of Theory of Mind (ToM), the capacity to attribute mental states to oneself and others and to recognize that these states may differ from one's own. \citet{kosinskiTheoryMindMight2023} reported that \mbox{GPT-3.5} performed comparably to nine-year-old children on classic false belief tasks adapted from developmental psychology. However, \citet{ullmanLargeLanguageModels2023} showed that it failed on trivial alterations of the tasks that preserved the requirement to track what a character knows in a story but changed whether the character's belief is false.

Why do models exhibit these failures? One explanation, developed by \citet{mccoyEmbersAutoregressionShow2024}, appeals to their training objective, which for pre-trained language models is to predict the next token in a sequence based on the statistical patterns of a massive dataset. Training biases models toward solutions that are probable given their training data, whereas counterfactual tasks are, by design, improbable: permuted alphabets, base-9 arithmetic, and bicycles riding pelicans (Figure~\ref{fig:pelican-bicycle}) are all statistically rare. A model optimized to follow common statistical patterns may struggle when those patterns are broken, however simple the underlying logic is. This suggests that a generative model's expertise can be tied to the distribution of its training data, within which it interpolates well and outside which it extrapolates poorly. \citet{mccoyWhenLanguageModel2024} find that these sensitivities shrink, but persist, in OpenAI's o1, a model trained specifically for reasoning (see Section~\ref{sec:reasoning} for discussion).

\subsubsection{Generalization Under Controlled Distributional Shift}
\label{subsec:controlled-distributional-shift}

Counterfactual tasks provide clues about the limits of generalization in large pre-trained models, but a more systematic approach is often needed to pin down what a given architecture can and cannot learn to generalize. The second strategy, training models from scratch on carefully designed datasets, gives researchers a way to control what the model has seen, so that they can test it on inputs that differ from the training data in a chosen way. Instead of drawing training and test sets at random from the same distribution, as in the i.i.d. setting, they partition the data so that the split tests a particular kind of generalization.

The main target of this research has been \emph{compositional generalization}, the ability to parse and produce novel combinations of familiar elements. In language, the principle of compositionality says that the meaning of a complex expression is determined by the meanings of its parts and the way they are syntactically combined \citep{partee1984compositionality}. The principle helps explain two features of language. The first is productivity: speakers can produce and understand a potentially infinite number of novel sentences from a finite stock of words and rules. The second is systematicity: any speaker who understands ``Jerry loves Paul'' can also understand ``Paul loves Jerry,'' because grasping the semantic contributions of ``Jerry,'' ``Paul,'' and the relational structure ``$X$ loves $Y$'' allows this knowledge to be redeployed with different fillers in the agent and patient roles (the one who loves and the one who is loved). The failure on the inverted pelican prompt (Figure~\ref{fig:pelican-bicycle}b) can be seen as a failure of systematicity: a compositional system would apply its grasp of the \textsc{riding} relation to any configuration of relata, however improbable the resulting scene.

Compositionality has long divided the two main paradigms in AI, classical symbolic architectures and connectionism, the approach underlying modern neural networks. Symbolic systems are compositional by design, since they manipulate and compose discrete symbols according to explicit syntactic rules. \citet{fodorConnectionismCognitiveArchitecture1988} famously posed a dilemma for connectionism. Either neural networks lack a compositional architecture and therefore cannot account for the systematicity and productivity of human language and thought, or, if they do account for these properties, it is because they implement a classical architecture. The linguistic abilities of modern LLMs have revived the debate over whether neural networks achieve genuine compositional generalization.

To test this, researchers use controlled distributional shifts, often with synthetic datasets \citep{lakeGeneralizationSystematicityCompositional2018}. A classic example is SCAN, which maps simple commands to action sequences. During training, a model might see the command ``jump'' paired with the action \textsc{jump}, and the command ``walk twice'' paired with \textsc{walk walk}. After training, it is tested on novel commands such as ``jump twice.'' For humans this task is trivial; we can readily infer that ``twice'' applied to ``jump'' means repeating the action token \textsc{jump}. A network that fails to produce \mbox{\textsc{jump jump}} has apparently not learned the compositional rule, even if it can recombine familiar fragments of the commands seen during training. The recurrent networks \citeauthor{lakeGeneralizationSystematicityCompositional2018} originally tested almost entirely failed in this way.

Research on compositional generalization in neural networks has since produced mixed results, and their interpretation is debated. We can distinguish two aspects of compositional generalization: \emph{lexical generalization}, where known items (e.g., words) are placed in new positions within familiar structures (e.g., sentence structures), and \emph{structural generalization}, where known items are presented in new structures not seen in training. Standard transformer models achieve near-perfect accuracy on tests of lexical generalization in synthetic benchmarks, but \citet{yaoStructuralGeneralizationHard2022} found that two such models, BART and T5, fail almost completely on tests of structural generalization. These benchmarks require the model to map each sentence to a formal representation of its meaning, or logical form. In one test, the training sentences nest prepositional phrases (such as ``on the table'') at most two levels deep, as in ``Ava saw a ball in a bowl on the table.'' The test sentences nest them more deeply, as in ``Ava saw a ball in a bowl on the table on the floor.'' In another, the training sentences attach prepositional phrases only to objects (``Noah ate the cake on the plate'') and the test sentences only to subjects (``The cake on the table burned''). These failures may be misleading, however. According to \citet{wuReCOGSHowIncidental2024}, they arise because models pick up on superficial artifacts in the benchmark's logical forms, such as variable names that were tied to word positions. When these artifacts are neutralized by meaning-preserving changes to the logical forms and to the training sentences, standard transformers do much better on some structural generalization tests.

Other researchers have explored training methods that encourage compositional generalization. One such method is \emph{meta-learning}, or learning to learn better by generalizing from exposure to many related learning tasks. \citet{lakeHumanlikeSystematicGeneralization2023} report that a standard transformer trained on a stream of distinct, randomly generated compositional tasks (``meta-learning for compositionality,'' or MLC) learns to infer the compositional rules of a new mini-language from a few examples. On novel instruction-following tasks, their model trained with MLC matches human accuracy and, when also trained on human-style responses, reproduces characteristic human inductive biases and error patterns, which sometimes deviate from perfect systematicity. Whether this work escapes the first horn of Fodor and Pylyshyn's dilemma is debated, however. Critics argue that the model's success remains brittle \citep{goodaleFodorPylyshynsSystematicity2023, woydtFodorPylyshynsLegacy2025}. It fails on trivial variations of learned structures, is sensitive to arbitrary features of the input (e.g., the specific mapping between labels and meanings), and cannot generalize beyond the structural constraints of its meta-training distribution (e.g., to a greater number of repetitions). In their view, these failures show once again that the model has acquired a sophisticated form of pattern matching rather than structure-sensitive rules or compositional competence in the classical sense. The debate thus turns on whether this kind of pattern matching or idealized rule-like competence better characterizes human compositional generalization.

\subsection{Beyond Behavioral Evaluation}
\label{sec:beyond-behavioral-evaluation}

Counterfactual tasks and controlled distributional shifts improve on naive benchmarks, since they minimize contamination and expose shortcuts, but they may still have blind spots. For example, success on a well-designed counterfactual task provides stronger evidence of competence than success on a standard benchmark, but it cannot conclusively settle the nature of the underlying processes. For example, \citet{huReevaluatingTheoryMind2025} argue that even if LLMs matched human performance on challenging variations of classic ToM tasks, we could not conclude that they engage in human-like ToM processes. Human ToM may involve simulation or causal modeling of other minds, processes that generalize flexibly to novel situations. A generative model could in principle reach the same task performance by memorizing and interpolating patterns in its training data. Echoing our discussion of Blockhead in Section~\ref{sec:rote-memorization}, the construct validity of ToM tests (whether they measure what they purport to measure) depends not just on input-output mappings but on the algorithms and representations that generate the outputs. We have independent reasons to posit ToM as a core socio-cognitive capacity in humans, among them its early emergence and, on many accounts, its specificity to agents and its dissociability from general intelligence. As \citet{huReevaluatingTheoryMind2025} suggest, analogous evidence might be needed to corroborate claims about emergent ToM in LLMs, for example whether abilities linked to ToM in human development, such as understanding irony and sarcasm, emerge together with false belief performance across successive stages of an LLM's training.

A related strategy, the \emph{signature-testing} approach, examines distinctive patterns of failure as well as success. It comes from comparative and developmental psychology, where characteristic patterns of error and bias (``signatures'') are used to compare psychological capacities across species and, increasingly, across biological and artificial systems \citep{taylorSignaturetestingApproachMapping2022}. When a model is trained only on successful task performance, the spontaneous emergence of distinctive errors might be strong evidence that the model and humans share the underlying process. But LLM pre-training includes ample examples of characteristic human errors, to which model performance is implicitly fit, so the reproduction of human biases is at best weak evidence that LLMs use the processes that generate those errors in human judgment.

Most of these limitations are inherent to behavioral evaluation as such. Behavioral evidence, even when combined with careful reasoning about training data and architectural constraints, is often insufficient to settle substantive questions about what LLM-based systems can and cannot do. Instead of inferring competence from input-output patterns alone, we can ask what representations and computations underlie a model's performance. Answering that question requires looking ``inside'' the model; this is the goal of mechanistic interpretability, which is the subject of our next section.

\section{Interpretability}
\label{sec:interpretability}

The main concern raised in Section~\ref{sec:generalization} was that input-output mappings alone provide insufficient evidence about the \emph{mechanisms} that lead from input to output in a given system, although careful behavioral evaluation, including analysis of the pattern of errors, can considerably narrow the hypothesis space. One source of further evidence is \textit{mechanistic interpretability}, which in a broad sense could be characterized as the search for mechanistic explanations of the behavior of deep neural networks \citep{olahZoomIntroductionCircuits2020}.\footnote{Mechanistic interpretability is one strand of a broader field, explainable AI (XAI). XAI includes non-mechanistic attribution methods designed to assign importance scores to input features in order to explain individual model predictions. When a network classifies an image as containing a dog, for example, an attribution method could identify that the pixels representing the dog's face were the main factor driving the classification. Philosophers have also examined the opacity of deep neural networks and what it would take to explain or understand them \citep{creelTransparencyComplexComputational2020,sullivanUnderstandingMachineLearning2022,duedeDeepLearningOpacity2023}. Here, we focus on methods that provide insight into the inner workings of neural networks.}

\subsection{The Explanatory Target of Interpretability}
\label{sec:explanatory-target}

Deep neural networks are often described as ``black boxes'' because the causal mechanisms that explain their behavior seem opaque to scrutiny. The metaphor is only partly apt. Every trained parameter of a network is known, and for any input we can record the activation of every unit during the forward pass, which is more access than any neuroscientist has to a brain. In principle, one could even provide a complete mathematical description of a large language model as a giant composite function, consisting of an absurdly complex sequence of linear and nonlinear transformations across many layers. But such a description, on its own, would be useless for explaining the network's behavior in specific contexts.

Consider, by analogy, the experiment of \citet{jonasCouldNeuroscientistUnderstand2017}, who tried to study a classic microprocessor in the way neuroscientists study brains. They had about as much access to the microprocessor as we have to an artificial neural network, including its complete wiring diagram and a simulation recording the voltage on every wire while it ran three video games. Yet the methods they used failed to provide any real understanding of how the microprocessor works, such as how logic gates (circuits that compute elementary true/false operations) implement arithmetic, how sequences of operations make up machine instructions (the processor's basic commands), and how instructions compose into programs. Deep neural networks are similar, and in some respects worse. Their opacity is exacerbated by their enormous number of adjustable parameters (a large language model may have hundreds of billions) and the sheer magnitude of their training data.
\subsubsection{Levels of Analysis}
\label{subsec:levels-of-analysis}

According to David Marr's influential proposal, an information-\hskip0pt processing system can be explained at three levels of analysis that each answer a different question \citep[ch.~1]{marrVisionComputationalApproach1982}. At the \textit{computational level}, which requires a theory of the task performed by the system, the question is ``What is the goal of the computation, why is it appropriate, and what is the logic of the strategy by which it can be carried out?'' At the \textit{algorithmic level}, it is ``[W]hat is the representation for the input and output, and what is the algorithm for the transformation?'' At the \textit{implementational level}, it is ``How can the representation and algorithm be realized physically?'' (p.~25). These levels are not wholly independent and can constrain each other, but the description of a system at one level is meant to be compatible with several hypotheses at the level below.

Artificial neural networks slightly complicate this picture, because they are usually ``simulated'' on conventional digital computers. Their implementation can accordingly mean two things: the physical realization of the model in the computer's silicon-based substrate, or the realization of an abstract computation by a particular trained network (a fixed architecture with fixed parameter values passing through activation states as it processes an input). Mechanistic interpretability typically targets the latter, network-based conception. As such, interpretability research abstracts away from engineering details such as the type of processing units on which the network runs, and focuses instead on the computations performed by the system. In this section, the implementational level accordingly means the level of \textit{architecture, parameters, and activations}, and the question is what algorithmic structure, if any, that architecture with those parameters realizes. An algorithmic explanation elucidates the flow of information through a network and the sequence of operations performed upon it.

\subsubsection{Implementation and Interpretation}
\label{subsec:implementation-and-interpretation}

Marr's algorithmic level asks for a description of an information-\hskip0pt processing system in terms of \emph{representations} and \emph{algorithms}: what intermediate variables the system uses, and what rules transform them from input to output. This target encompasses two questions that can be usefully distinguished.

The first question concerns the \emph{implementation} relation, that is, the conditions under which a system can be said to implement a candidate algorithm. Many argue that for a neural network to implement an algorithm, it is not sufficient that the network and algorithm produce identical outputs given identical inputs. On this view, there must also be a mapping from the network's internal states, at the implementational level just defined, to the algorithm's intermediate variables. In the formulation of \citet{chalmersDoesRockImplement1996}, stated for physical systems in general, ``causal relations among states of a physical system must mirror formal relations among states of the automaton [the abstract computation]'' (p.~311). Implementation in this sense is a relation between Marr's implementational and algorithmic levels. As we will see in Section~\ref{sec:causal-abstraction}, the mapping must also be counterfactually robust, in that ``the connection between connected states must be reliable or lawful, and not simply a matter of happenstance'' (p.~313). If the relevant internal state had been different (under some appropriate intervention), the downstream states and outputs would have changed as specified by the algorithm.

The second question regards \emph{semantic interpretation}. Even if we know that the causal structure of a neural network can be mapped to an algorithm, we still have to decide what each variable of the algorithm represents (i.e., which feature of the input or task it is about). In practice, content attributions are constrained by the causal role of variables in the candidate computational model, background assumptions about what the model's inputs and outputs mean, and the range of interventions and test cases with respect to which the candidate model makes correct predictions. In deep learning, the corresponding problem is \textit{feature labeling}. By studying a network's internal activations, researchers aim to determine which features are encoded where. For computer vision models, for example, such features might be edges, textures, or shapes in the image input. For a language model, the question might be whether a pattern of activations encodes a syntactic property (e.g., the grammatical number of the subject in a sentence) or a surface-level proxy (e.g., the presence of a particular suffix).

These two questions map onto distinct types of error in interpretability research. The first is \textit{causal illusion}, where we ascribe the wrong causal organization to a neural network on the basis of spurious correlations or misleading causal interventions. The second is \textit{semantic illusion}, where we correctly identify a causal mechanism but misidentify what its variables represent (see Section~\ref{sec:semantic-interpretation}).

\subsubsection{Mechanisms, Algorithms, and Medium Independence}
\label{subsec:mechanisms-algorithms}

The label ``mechanistic interpretability'' is a bit ambiguous. On the face of it, it might suggest that interpretability researchers focus on studying the components and activities of concrete mechanisms in neural networks at the implementational level, such as units, attention heads, and weights. On the so-called ``new mechanist'' view in the philosophy of science, for example, many scientific explanations describe such mechanisms: organized systems of parts whose activities and interactions produce the phenomenon of interest \citep{machamerThinkingMechanisms2000}. In the case of neural networks, the relevant phenomenon is the network's behavior on a task of interest, and the relevant mechanism is typically a subset of the network's components, together with the connections among them, that is causally responsible for that behavior, also known as a \textit{circuit} \citep{olahZoomIntroductionCircuits2020,wangInterpretabilityWildCircuit2022}. \citet{wangInterpretabilityWildCircuit2022}, for example, identified a circuit of 28 attention heads by which a small language model predicts the indirect object of a sentence. 

Some new mechanists have argued that Marr's algorithmic-level descriptions are themselves ``mechanism sketches,'' or gappy descriptions of implementing mechanisms that mention only some of the relevant parts \citep{piccininiIntegratingPsychologyNeuroscience2011, piccininiPhysicalComputationMechanistic2015}. Those descriptions are abstract only in the sense that they omit details of the concrete mechanism by which a system performs a task. On a more traditional view, however, Marr's algorithmic level specifies an algorithm as a bona fide abstract object: a computational structure describing the variables and operations that a system implements when its internal states map onto them (Section~\ref{subsec:implementation-and-interpretation}). Both views are compatible with the claim that one algorithm can run on many substrates, but they understand this medium independence differently: as a form of abstraction by omission, or as many concrete systems realizing one abstract structure \citep{williamsTwoSensesMedium2025}. As we shall see, the theoretical framing of some research in mechanistic interpretability sits more naturally with the second view (Section~\ref{sec:causal-abstraction}), though a full discussion of this debate lies beyond the scope of this Element. It will suffice to say that mechanistic interpretability, as we understand it here, aims at an algorithmic-level explanation validated by intervention on the implementation.

\subsection{From Correlation to Causation}
\label{sec:correlation-to-causation}

Methods for studying a network's internal states fall roughly into two categories: observational methods that involve reading information off recorded activations, and interventional methods that involve changing the activations and observing the effect on the output.

\subsubsection{Probing and Decodability}
\label{subsec:probing-decodability}

One of the simplest and most widely used techniques for investigating a network's internal states is \textit{probing}, also called diagnostic classification \citep{alainUnderstandingIntermediateLayers2017, belinkovProbingClassifiersPromises2022}. Probing studies aim to go beyond behavioral data to determine what kind of information can be extracted from these states, by training a separate, simple model (the probe) to predict some property from them. As we saw in Section~\ref{sec:history-language-models}, when a language model processes a sentence, each layer produces, for each token, an \textit{activation vector}: an ordered list of numbers recording the network's intermediate computation about that position at that stage. These vectors contain everything the network has computed about that token position so far, and later layers have nothing else to draw on; but they cannot be interpreted by human researchers directly.

\begin{figure}[tp]
\centering
\includegraphics{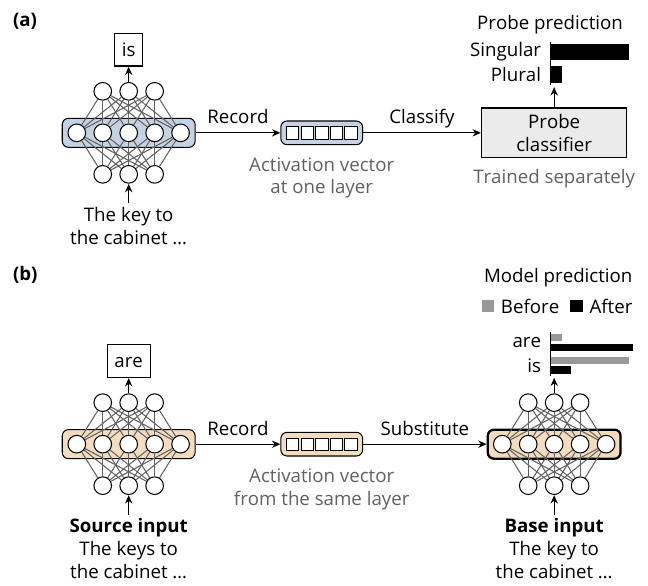}
\caption{\textbf{Probing and interchange intervention.} A toy neural network stands in for a language model, with the input sequence at the bottom and the output at the top; the bars are output probabilities. In probing (a), the activation vector at one layer is recorded and fed to a separately trained classifier that predicts the subject's grammatical number. In interchange intervention (b),  the activation vector at one layer is recorded when the input has a plural subject, then swapped in for the same vector when the input has a singular subject. After this intervention, the model's prediction shifts from \textit{is} toward \textit{are}, suggesting that the layer plays a causal role in the computation of subject-verb agreement. (In a real transformer, this is typically done for a specific token position.)}
\label{fig:probing-intervention}
\end{figure}

Probing (Figure~\ref{fig:probing-intervention}a) begins with a hypothesis that the network tracks some property $Z$, say the grammatical number of a subject noun phrase or whether a sentence expresses positive or negative sentiment. This generally involves collecting a set of samples labeled with the target property (from human annotation or linguistic analysis), feeding these samples as input to the network, and capturing the network's activations in a given layer in response to each input, at a token position such as the subject noun or the final word. The resulting dataset of activation-label pairs can be used to train the probing \textit{classifier}, a model whose sole job is to predict each sample's label (``singular'' or ``plural,'' say) from the corresponding activations. It is trained after the network and never influences how the network processes inputs. If the probe can predict the target property with high accuracy on held-out examples (labeled examples not used to train the probe), information about $Z$ is \textit{decodable} from that internal state, meaning that the activations carry enough information to determine $Z$, at least on the inputs tested.

Many probes are \textit{linear} classifiers, meaning that they combine the components of the activation vector only by weighted sums. Linear probes are favored because their success shows that the relevant information is present in a form that a weighted sum can read off.\footnote{A linear operation forms a weighted sum of its inputs plus a constant, the same kind of operation that makes up much of a transformer's native computations. This is by contrast with nonlinear functions that involve thresholding, such that the effect of an input changes above a certain threshold value. A nonlinear probe, such as a small multilayer network with nonlinear activation functions, can combine and threshold its inputs. This creates a risk that the probe might \emph{construct} the target property instead of actually decoding it from the network's activations. Strong performance by a nonlinear probe, then, may reflect computation done by the external probe rather than a variable that the network itself represents internally \citep{belinkovProbingClassifiersPromises2022}.} Information accessible by linear combination has a special status in interpretability research (see Section~\ref{subsec:choosing-causal-mediators}). \citet{belinkovProbingClassifiersPromises2022} reviews a large body of work that has used probes to decode morphological, syntactic, and semantic properties, such as parts of speech, syntactic dependencies, and subject-verb number agreement.

However, probing is limited in its ability to answer questions about semantic interpretation. Drawing on mainstream philosophical \mbox{theories} of representation, \citet{hardingOperationalisingRepresentationNatural2023} distinguishes several conditions on the claim that a network represents a property $Z$ (the first two matter here; the third, the capacity for misrepresentation, is taken up in Section~\ref{sec:representation-world-models}). First, an activation pattern must \textit{carry information} about $Z$, which means that it must vary with $Z$ systematically enough for $Z$ to be recovered from it. Second, the network must also \textit{use} that information, in that the activation pattern should causally influence the network's behavior in relevant tasks. Standard probing methods only provide evidence for the first condition, because the activations at a layer include information that later layers may discard, overwrite, or otherwise ignore. For example, \citet{ravichanderProbingProbingParadigm2021} show that models may end up encoding linguistic properties that are not required or used for the tasks on which they are trained. 

Claims about what algorithm a network implements are first and foremost causal claims. They assert that specific internal states play specific causal-functional roles in producing behavior. Decodability is only a first step toward such claims, since it identifies candidate internal variables that might be \emph{causally relevant} to the network's behavior, that is, that might play a systematic role in determining its outputs.

\subsubsection{The Role of Interventions}
\label{subsec:role-of-interventions}

Suppose that a language model predicts subject-verb agreement correctly across many sentences, and that a probe trained on its activations recovers the grammatical number of the subject with high accuracy. As we have seen, high probing performance alone does not entail that the model \textit{uses} this information to generate outputs. The model could rely instead on superficial lexical cues that simply happen to correlate with grammatical number in its training data. If we want to understand what information the model represents about the input, and how that information is processed through step-by-step computations across layers to drive output predictions, we need to intervene directly on the model to reveal its causal structure.

In the philosophy of science, \textit{interventionism} holds that causal relationships are best understood in terms of what would change under interventions or manipulations to parts of the system \citep{woodwardMakingThingsHappen2005}. More specifically, a variable $X$ is considered a cause of a variable $Y$ if there exists a possible intervention on $X$ that will change $Y$ (or the probability distribution of $Y$). An \textit{intervention} on $X$ sets it to a value ``surgically,'' affecting $Y$ only through $X$ and through no other pathway. Interventionism eschews regularity or correlational notions of causation. If we set $X$ to a particular value (overriding whatever value it would otherwise have taken) and we observe that $Y$ changes, we can generally infer that $X$ is causally relevant to $Y$.

The simplest intervention on a neural network, and among the oldest causal methods in connectionist research, is an \emph{ablation} (also known as \emph{lesioning}). Ablations set the activation of some component, such as a single unit to a whole layer, to zero (or to some fixed value) during the forward pass. By observing the resulting change in behavior, researchers can draw inferences about the causal role of the ablated component. However, setting a component to zero can produce internal states that the network rarely or never occupies in ordinary conditions. These out-of-distribution states can have downstream effects that do not actually provide relevant evidence about the component's ordinary causal role. Furthermore, an ablation by itself may provide evidence that a behavior can depend on a component, but not necessarily \textit{what} information the component contributes. For example, if the model's predictions about subject-verb agreement are degraded after a component is ablated, that may be because the component specifically carries causally relevant information about the subject's grammatical number, or it may tell us that its removal disrupts processing more broadly.

A more informative intervention sets an internal state to the value it takes on a different input. In the example of subject-verb agreement, we can run the model on a sentence containing a singular subject (the \emph{base} input) and replace just the activation vector at the subject's token position, at a given layer, with the corresponding activation vector when the input has a plural subject (the \emph{source} input), leaving everything else the same. This is a common intervention method used in mechanistic interpretability research, known as \textit{activation patching} or \textit{interchange intervention} (Section~\ref{sec:causal-abstraction}). If the model switches its prediction from the singular verb to the plural verb as a result of this intervention (Figure~\ref{fig:probing-intervention}b), we have evidence that the activation vector we intervened on contains information about grammatical number, and that such information is in fact causally implicated in producing agreement behavior.

\subsubsection{Choosing Causal Mediators}
\label{subsec:choosing-causal-mediators}

Showing that some information about a feature is used by the model to generate its outputs requires suitable interventions on patterns of activation encoding that information. One practical obstacle to the design of interventions is that we first need to decide what the relevant internal ``variables'' of the network are. LLMs, for example, may contain billions of parameters and produce a high-dimensional activation vector at every layer for every token position in the input sequence. Intervening on the full activation vector for a given layer and token at once (by replacing it wholesale) would in practice tell us little about which part of the activations encodes information that is causally relevant to the task. Ideally, we want a principled way of selecting candidate \emph{causal mediators}: variables that can be measured and manipulated in well-defined ways, and that plausibly carry the information whose causal role we want to assess.

The most obvious proposal might be to treat individual \emph{units} of the network as causal mediators, since units are the components whose activation values make up the activation vector. This suggestion has a precedent in neuroscience, where it was long posited that specific neurons or small groups of neurons could be responsible for representing specific classes of stimuli or concepts. The classic example is the proverbial ``grandmother cell,'' often used as a foil in debates about neural coding: a neuron that would activate exclusively in response to the mental image or concept of a subject's grandmother. If units in an artificial neural network were like grandmother cells, we could simply try to intervene on those units one by one to understand how the network computes.

In practice, targeting individual units as causal mediators, whether we ablate them or patch them with values from another input, can be problematic. A given unit may participate in several computations, in which case intervening on it changes several internal variables at once. Furthermore, a computation may be distributed across many units, in which case intervening on one of them produces little change even if it does carry relevant information, because downstream components draw the same information from other, redundant units. Either way, the causal interpretation of the single-unit intervention is underdetermined.

In practice, individual units in neural networks (particularly language models) typically do encode information about several semantically unrelated properties, a phenomenon known as \emph{polysemanticity} \citep{elhage2022superposition, bricken2023monosemanticity}. A single unit in a language model might, for example, activate strongly for capitalized words, for animal names, and for single-digit numbers. We say that such a unit is \emph{sparse}, in that it activates for only a small fraction of inputs, but not \emph{selective}, since it may activate for any of several unrelated reasons. Polysemanticity is the flip side of distributed representation, which was already familiar in earlier connectionist research \citep{rumelhartParallelDistributedProcessing1987}: concepts are often represented by patterns of activity that are spread across many units within the network. When components of distributed representations overlap, the same units might simultaneously represent multiple features. When features are represented as directions in the network's activation space, they may not align with the axes defined by individual units.

\begin{figure}[t]
\centering
\includegraphics{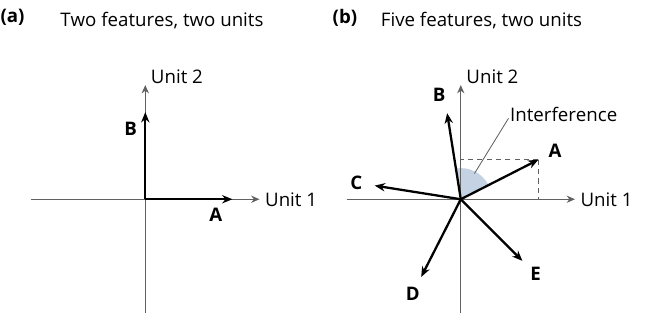}
\caption{\textbf{Superposition.} A two-dimensional version of a toy model of superposition from \citet{elhage2022superposition}. In (a) there are as many units as features, so each feature is encoded by its own unit. In (b), five features share two units. Each feature is now a direction in activation space that is not aligned with any unit (dashed lines indicate direction A's components on both units). Since no two directions are at right angles, activity along one direction bleeds into the others (the shaded angle indicates this interference). The closer two directions are to a right angle, the less they interfere.}
\label{fig:superposition}
\end{figure}

The leading explanation of why networks represent information in this way is \emph{superposition} \citep{elhage2022superposition}: a network represents more features than it has units by encoding them in overlapping directions, at the cost of some interference between features. If each unit of a layer whose activation vector has $d$ components encoded one concept, the layer could represent at most $d$ concepts, but the training data may contain far more than $d$ concepts relevant to the network's tasks. In a language model, the vocabulary alone often exceeds $d$. \citet{elhage2022superposition} showed in toy models that networks solve this problem through superposition. Orthogonal directions are at right angles to one another and therefore do not interfere with one another. Directions that are nearly orthogonal interfere only slightly. For example, a three-dimensional space that must encode five features cannot give each feature its own axis, but five directions can coexist in three dimensions if they are close enough to being orthogonal and if the concepts are sparse (Figure~\ref{fig:superposition} shows a two-dimensional version of this scenario). This works in practice because the set of features that end up being useful for a model is often sparse in training data; since sparse features are rarely active together, the residual interference between directions encoding features remains tolerable and doesn't collapse performance \citep{bricken2023monosemanticity}. The outcome is polysemanticity, since each axis (i.e., each dimension of the vector space, associated with the activation of a single unit) then participates in encoding several features. Larger networks can represent far more than $d$ features by encoding them as directions in the $d$-dimensional space that are nearly orthogonal when $d$ is large. 

Superposition presupposes the \emph{linear representation hypothesis} \citep{parkLinearRepresentationHypothesis2023}: meaningful features correspond to linear directions in activation space, that is, to weighted combinations of many units. Word embeddings exhibit such linear structure, as in the classic example of \citet{mikolovLinguisticRegularitiesContinuous2013}, where the vector for ``king'' minus ``man'' plus ``woman'' lands close to ``queen'' (see Section~\ref{sec:history-language-models}). If features are encoded as linear directions in activation space, then the search for causal mediators becomes a search for the right directions. Probing with linear classifiers supplies candidate directions when we already have a hypothesis about the target property. The probe is trained on activations labeled for that property, and the weights it learns define a direction in activation space. \emph{Dictionary learning} methods start from the activations alone, with no hypothesis about which properties are encoded. They are called \emph{unsupervised} because they do not use predefined labels. In one such method, a separate network called a sparse autoencoder is trained on a large sample of a layer's activation vectors. It learns a ``dictionary'' of linear directions (typically many more than the layer has units) by reconstructing each activation vector as a weighted sum of some of those directions \citep{bricken2023monosemanticity}. The sparse autoencoder's learning signal is how closely the reconstructed activation vector matches the original, together with a sparsity penalty that incentivizes it to use just a few directions to reconstruct each activation vector. The linear directions in this learned ``dictionary'' may therefore correspond to features that were not anticipated by researchers, who then have to work out what each of them encodes \emph{post hoc}. Although they differ in this respect, probing and sparse autoencoders provide the same kind of evidence: linear directions in activation space that are candidates for representing specific features, and whose causal role can then be tested via intervention.

\subsection{Implementation and Causal Abstraction}
\label{sec:causal-abstraction}

Intervention methods such as interchange interventions can help us determine whether some target property, such as a particular syntactic feature, is represented by a language model and causally relevant to its behavior. But this is insufficient to understand language models and other neural networks the way we understand classical computer programs, which requires showing that the network \emph{implements} a particular algorithm. What we need, therefore, is a principled way to test \emph{variable alignment}: whether some internal variables in the network play the same causal roles as the variables in a hypothesized algorithm. This can be formalized in the framework of causal abstraction, originally developed to relate causal descriptions of a system at different levels of grain \citep{rubensteinCausalConsistencyStructural2017, beckersAbstractingCausalModels2019}, then applied to neural networks \citep{geigerCausalAbstractionsNeural2021,geigerCausalAbstractionTheoretical2025}.

To compare a neural network with an algorithm, we need a common language for describing both. That language is provided by causal models \citep{pearlCausalityModelsReasoning2009}. A \emph{causal model} specifies a set of variables together with update rules that determine how each variable depends on the others. Programs can be treated as causal models \citep{icardProgramsCausalModels2017}, and so can neural networks. The central intuition of causal abstraction is that the variables of a large, complex causal model can be (a) clustered into sets and (b) aligned with the variables of a simpler causal model with fewer high-level variables.

More formally, the alignment requires two mappings. The first is a \emph{translation map} $\tau$ that reads a state of the algorithm off a state of the network. Given the values of the network's activations, it returns the values of the algorithm's variables. The second, the \emph{intervention map} $\omega$, does the same for interventions: it pairs an operation on the network's activations with the intervention on the algorithm that this operation realizes. Forcing an intermediate variable to a particular value in the high-level algorithm must be matched by a corresponding intervention on activations of the neural network that brings about the same change. More precisely, take any intervention on the network that $\omega$ maps to a corresponding intervention on the candidate algorithm. Performing this intervention on the network and then translating the resulting state with $\tau$ must produce the same state as performing the corresponding intervention on the algorithm. The map $\omega$ is defined only for a class of admissible interventions determined by the proposed alignment; implementation claims are always relative to that class.

Consider the \textit{Hierarchical Equality Task} (the running example of \citealp{geigerCausalAbstractionTheoretical2025}). The input consists of two pairs of symbols, $(X_1,X_2)$ on the left and $(X_3,X_4)$ on the right, and the label is \textsc{Same} if the two pairs stand in the same relation (both equal, or both unequal) and \mbox{\textsc{Different}} otherwise. A natural algorithm introduces two intermediate variables, set to True or False according to whether each pair matches,
\[
Y_1 := (X_1 = X_2), \qquad Y_2 := (X_3 = X_4),
\]
and outputs whether these two values agree:
\[
O := (Y_1 = Y_2).
\]
This algorithm is itself a high-level causal model, with the $X_i$ as its inputs, $Y_1$ and $Y_2$ as its intermediate variables, and $O$ as its output. In the context of interpretability research, the low-level causal model is a trained network that solves the same task, containing many interconnected units whose activations across layers are its internal variables. To show that the network implements this algorithm, we must find activations that play the causal role of $Y_1$, and others that play the role of $Y_2$. For $Y_1$, for example, we should look for activations from which the translation map reads off whether the left pair is a match, and whose manipulation changes the network's output in the exact same way that a corresponding change in $Y_1$ would change $O$ in the algorithm.

\begin{figure}[p]
\centering
\includegraphics{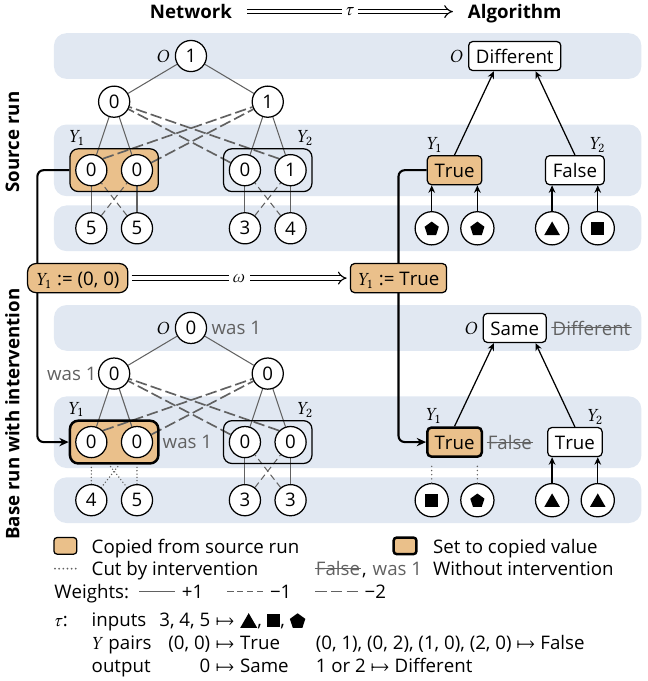}
\caption{\textbf{Causal abstraction in the Hierarchical Equality Task} (loosely adapted from \citealp{geigerCausalAbstractionTheoretical2025}). A simple but real neural network (left-hand side) takes as inputs the numbers of sides of four polygons. Each unit beyond the input layer outputs the weighted sum of the units below it, or 0 if that sum is negative. As a result, each outlined pair of units records how far each of its two inputs exceeds the other, and is (0, 0) exactly when its shapes match. The map $\tau$ translates activation values of the network into values of the aligned variables (shaded bands) of a candidate algorithm (right-hand side). Before intervention, the source run (top row) and the base run (gray values, bottom row) both output Different. An interchange intervention patches the $Y_1$ pair with its values from the source run; under the intervention map $\omega$, this corresponds to setting $Y_1$ to True. After intervention, both models output Same. Under the translation $\tau$, the models agree in every band for every input and every interchange intervention on $Y_1$, $Y_2$, or both, so the algorithm is a causal abstraction of the network.}
\label{fig:causal-abstraction}
\end{figure}

This condition can be tested with interchange interventions on both models (Section~\ref{subsec:role-of-interventions}). Suppose the network is run on a base input whose left pair does not match, and the activations hypothesized to encode $Y_1$ are replaced with their values from a run on a source input whose left pair does match (Figure~\ref{fig:causal-abstraction}). In the figure, the patch sets the outlined pair of units labeled $Y_1$ to $(0,0)$, and $\omega$ pairs this operation with setting $Y_1$ to True in the algorithm. The network's output changes to 0, which $\tau$ translates as \textsc{Same}, the algorithm's own output once $Y_1$ is set to True. If the output changes as if $Y_1$ had changed, and does so across a systematic range of input pairs, we can infer that those activations play the same causal role as $Y_1$ in the network's computation. If the network and the high-level algorithm have the same counterfactual behavior under aligned interchange interventions, then, we have evidence that the algorithm is a causal abstraction of the network under that alignment.

\subsection{Semantic Interpretation}
\label{sec:semantic-interpretation}

Suppose a study using interchange interventions appears to support the claim that some internal structure in a neural network plays the causal role of an intermediate variable in a candidate high-level causal model (e.g., the variable that mediates ``left pair matches'' in the Hierarchical Equality Task). This leaves two questions open. The first is whether the network implements the high-level causal model specified under that alignment rather than another, or none at all; we return to that question in Section~\ref{sec:triviality-generalization}. The second, assuming that the high-level model correctly abstracts the network's causal structure, is what the variable represents. In practice, several candidate properties can be almost co-extensive on the training data and evaluation data, and the model may rely on whichever is easiest to compute. An internal feature that predicts positive movie reviews suggests the label \textsc{positive sentiment}, for example. But in the training corpus positive sentiment should be highly correlated with specific lexical triggers (e.g., ``excellent,'' ``brilliant''). A probe trained to predict sentiment and a probe trained to predict those surface-level lexical items may then both perform well to decode the same feature, even though the two labels are distinct hypotheses. 

We should thus treat the semantic interpretation of a variable as an empirical hypothesis open to falsification. The hypothesis that a variable $Y$ encodes a property $Z$ predicts two things: $Y$ should respond to $Z$ in inputs constructed so that $Z$ varies while other candidate properties are held fixed; and intervening on $Y$ should change the model's outputs as if $Z$ had changed. For the sentiment hypothesis, inputs that are clearly positive but contain no evaluative adjective (e.g., ``I have already booked tickets to see it a second time'') would test whether $Y$ still activates, and inputs in which a positive adjective carries no positive sentiment (e.g., a British viewer dryly calling \textit{Cats} a ``brilliant'' movie) would test whether it remains inactive. A credible feature label should still make correct predictions across these kinds of controls. If its predictions fail to generalize, the label was probably wrong, and with it the variable we posited.

Here is a real example of this kind of failure. As explained in Section~\ref{subsec:choosing-causal-mediators}, dictionary learning allows researchers to automatically identify candidate sparse features encoded by linear directions in a language model, without having to train individual probes. Those features come without labels and are far too numerous to inspect by hand, so they are often interpreted automatically, by prompting a language model to describe what the inputs that activate them the most all have in common. The resulting label can seem convincing at first, but turn out to be misleading under closer inspection. For example, in the feature browser accompanying \citet{templeton2024scaling}, one feature was labeled ``Love, passion, relationships.'' In fact, this feature activates most strongly for inputs containing the eighth-note symbol (♪), conventionally used to mark transcribed song lyrics, and it activates specifically on the tokens mapping to that symbol. Because song lyrics are often about love and relationships, the surrounding contexts in top-activating inputs support a superficially plausible semantic interpretation even though the feature itself appears to be tracking a typographic marker. This is an instance of semantic illusion: the interpreter mistakes a semantic regularity in the contexts containing a feature's actual trigger for a clue to what the feature represents.

In practice, then, causal abstraction and semantic interpretation are arguably entangled. Proposing a candidate algorithm already involves interpretive choices about which variables to posit and how to understand their values, and different choices lead to different candidate algorithms. Interchange interventions by themselves do not provide an interpretable label for a variable, but they can test whether a proposed label tracks a behaviorally relevant mediator rather than an epiphenomenal correlate.

In this section, when we say that an internal variable ``represents $Z$,'' we mean it in a deliberately minimal and methodologically tractable sense: the variable carries information about $Z$, and the system uses that information under admissible interventions. Whether such variables qualify as representations in a stronger philosophical sense is a further question. As Section~\ref{sec:representation-world-models} discusses, mainstream theories of representation typically involve a \emph{normative} dimension: the system must also have the function of tracking $Z$, so that cases in which it fails to do so can be treated as representation errors (misrepresentations) rather than evidence that we assigned the wrong content. Causal interventions can help identify candidate representational vehicles (the internal states that do the representing) and their contents, but their status as representations in this stronger sense may depend on additional factors such as the system's learning history, selection pressures, and/or the norms implicit in the system's task.

\subsection{Triviality and Generalization}
\label{sec:triviality-generalization}

\citet{putnamRepresentationReality1988} argued that if we allow sufficiently flexible mappings between physical states and computational states, virtually any physical system implements any finite-state computation (one that steps through a finite number of states according to fixed rules), which would make implementation claims trivial. The standard reply is that such mappings are gerrymandered, fitted after the fact to the states that a system happens to pass through, whereas implementation requires that the computation's transition rules would hold whatever state the system were in, including for transitions that never occur in the actual run \citep{chalmersDoesRockImplement1996}.

As we saw, causal abstraction builds in this requirement, since interchange interventions force the network into states it does not reach on its own. But the flexibility Putnam exploited in the mapping from physical to computational states can be reintroduced in the translation \mbox{map $\tau$}. Recall that a feature is typically a direction in activation space, that is, a weighted combination of many units rather than a single unit. To handle this, $\tau$ is normally allowed to \textit{rotate} the axes of activation space. The original axes correspond to individual units. A rotation changes nothing in the network. It gives the coordinates of the same activation state along new axes, still at right angles to one another, each of which is a weighted combination of units. The rotation is chosen so that the direction that carries a high-level variable (such as $Y_1$ in the Hierarchical Equality Task) becomes one of the new axes. $\tau$ can then read $Y_1$ off that coordinate, and an interchange intervention can set that coordinate independently from the others (without interference). However, nothing in the framework of causal abstraction limits $\tau$ to rotations. \citet{sutterNonlinearRepresentationDilemma2025a} prove that, under mild assumptions, a sufficiently complex translation can make almost any network qualify as implementing almost any algorithm. They also show that a randomly initialized language model can be made to pass the interchange intervention test for a task that it literally cannot perform. Their construction relies on the assumption that a layer's activations preserve all the information in the input. A translation free to compute anything from the activations can then work out by itself the value of any of the algorithm's variables, whether or not the network computes that variable. Run in reverse after an intervention, it can also pick activations that make the network produce the output the algorithm calls for. A rotation has no such power. Since each of its axes is a weighted combination of units, it can read off only the variables that the network encodes along linear directions. Restricting $\tau$ to rotations therefore blocks the construction, but only by assuming that this is how networks encode their variables, which is the linear representation hypothesis of Section~\ref{subsec:choosing-causal-mediators}. Without some such assumption about how the network encodes information, causal abstraction risks being vacuous.

\looseness=-1 Implementation claims are relative to a class of admissible interventions (Section~\ref{sec:causal-abstraction}). They risk becoming trivial if the alignment may use an arbitrary translation and, with it, arbitrarily complex interventions on the network. However, as \citet{geigerHowCausalAbstraction2025} note, a gerrymandered mapping will often fail to predict how the network behaves on novel inputs. Implementation claims are therefore most compelling when they have been validated on new inputs, domains, or distributions, and under systematic counterfactual manipulations. As we have seen, a network may score the same on a benchmark whether it implements the hypothesized algorithm or a shortcut that happens to work there (Section~\ref{subsec:counterfactual-tasks}). The algorithmic description, with its mapping, predicts how the network will behave on counterfactual inputs designed to tell these hypotheses apart. Of course, once the new behavior has been observed, another gerrymandered mapping could be constructed to fit it too, so the metaphysical problem remains. The proponent of causal abstraction can reply that only an intelligible algorithmic description, grounded in the task's structure, lets us predict in advance how the network will behave on a domain we have not yet examined. On this view, for the purposes of interpretability research, the mappings that deserve to be called ``natural'' are the ones that let researchers predict the network's behavior on new inputs \citep{geigerHowCausalAbstraction2025}.

\subsection{Summary}
\label{sec:ch3-summary}

Probing, interchange interventions, and causal abstraction supply a test that behavioral evaluation alone cannot. A claim about the algorithm a network implements is credible to the extent that it predicts the network's behavior on new inputs and under intervention. These methods have limits of their own. They presuppose full access to weights and activations, are often computationally expensive, and are open to new forms of artifact and misinterpretation.\footnote{\citet{templeton2024scaling}, for example, suggest that extracting all the features of a production LLM with unsupervised methods (like dictionary learning) would take much more computation than training the model in the first place.} Section~\ref{sec:implications} asks what this evidence implies for the philosophical questions with which this Element began.

\section{Implications and Future Directions}
\label{sec:implications}

So far we have been concerned mainly with empirical and methodological questions: how generative AI models work, how their capacities can be tested behaviorally, and how we can investigate the computations and representations that underlie them. This evidence bears on philosophical questions, old and new, about the nature of AI systems and how they compare to human cognition. This closing section takes up three of them: whether systems trained primarily on text represent the world beyond text, whether they reason, and whether they can be ascribed agency or consciousness.

\subsection{Representing the External World}
\label{sec:representing-world}

Generative AI models are mostly trained on pre-existing datasets, without direct interaction with the world. LLMs in particular are trained primarily on text scraped from the internet. Yet they generate sentences that seem meaningful to us and appear to be about the world we inhabit. This raises deep philosophical questions about whether they can refer to the external world and whether they possess internal representations with extralinguistic content.

\subsubsection{Meaning and Reference}
\label{sec:meaning-reference}

Language models appear to face a version of the grounding problem posed by \citet{harnadSymbolGroundingProblem1990}: how can a system's internal states and outputs be \emph{about} things in the world, rather than merely related to other states and outputs? Suppose, as Harnad suggests, that you tried to learn a new language from scratch by studying a monolingual dictionary. Each definition introduces further undefined words, such that you would be stuck in \doublequoted{a merry-go-round, passing endlessly from one meaningless symbol or symbol-string (the definiens) to another (the definiendum), never coming to a halt on what anything meant} (p.~339). A language model trained exclusively on a text corpus seems to be in an analogous predicament. It can learn the statistical patterns of co-occurrence between words, but modeling such patterns does not by itself seem sufficient to connect its tokens to their nonlinguistic referents, independently of how human readers interpret its outputs \citep{molloVectorGroundingProblem2025}. This motivates the critical view that LLMs are constitutively unable to learn the meanings of linguistic terms \citep{benderClimbingNLUMeaning2020}, and indeed that their outputs are intrinsically meaningless \citep{hattiangadiOutputsLargeLanguage2026} even if they might be fictionally meaningful via a form of make-believe \citep{malloryFictionalismChatbots2023}.

This debate depends on substantive metasemantic commitments.\footnote{A semantic theory specifies \emph{what} the meanings of expressions are, whereas a meta\-semantic theory explains the facts about language users and the world \emph{in virtue of which} those expressions have those meanings.} A first line of response to the critical view draws on the externalist theories of reference of \citet{kripkeNamingNecessity1980} and \citet{putnamMeaningMeaning1975}. According to these theories, linguistic expressions can refer to objects in the world not through speakers' descriptive knowledge or direct experience, but through causal-historical chains connecting current usage to an initial \doublequoted{baptism,} and through deference to other speakers in a division of linguistic labor. If the training data contains referential terms embedded in such chains, LLMs may inherit these referential connections \citep{mandelkernLanguageModelsWords2024}. Kripke's arguments from ignorance and error show that speakers can refer successfully with minimal or even incorrect beliefs about referents. By the same token, words generated by LLMs could refer to extralinguistic entities and properties, provided LLMs belong to a linguistic community with the right causal-historical connections between words and referents.\footnote{This presupposes that LLMs' outputs token the same word types as the outputs of the community whose causal-historical connections they inherit. Since LLMs process and generate tokenized text in which individual tokens often correspond to subword units rather than complete words, this is not a trivial assumption: which word an utterance tokens plausibly depends on how it was produced \citep{stojnicJustWordsIntentions2022}.}

The externalist strategy faces a challenge about the role of intentions in reference transmission \citep{ostertagLanguageModelsExternalism2025}: on Kripke's account, a speaker must \emphasis{intend} to use a name with the same reference as the person from whom they learned it, and it is unclear whether LLMs can form such intentions. One way to rescue the claim that LLMs' outputs refer is to embrace a more \doublequoted{austere} account of reference borrowing that simply involves mechanical repetition instead of requiring intentions \citep{peppReferenceIntentionsLarge2025}. A similarly minimalist view, which \citet{ledermanAreLanguageModels2024a} call \emphasis{bibliotechnism}, holds that LLMs are just cultural technologies like books and libraries \citep{farrellLargeAIModels2025}. On this view, their outputs are derivatively meaningful because they causally inherit meaning from the human-produced text in their training data. For \citet{borgLLMsTuringTests2025}, such inherited, derived meaning is sufficient for the outputs of LLMs to have type-level semantic content, through semantic deference to the linguistic community, even though LLMs lack the \doublequoted{original intentionality} required for agency or conscious understanding (see also \citealp{grindrod2024large}, who argues that LLM outputs can have linguistic intentionality without mental intentionality).

\enlargethispage{\baselineskip}A further challenge for these intention-free views is what \citet{ledermanAreLanguageModels2024a} call the \doublequoted{novel reference problem.} LLMs appear able to introduce new names for entities, including entities they create (such as components of ASCII art drawn via text). Novel reference seems to require some form of referential intention, which mechanical transmission from the training data presumably cannot provide. \mbox{Lederman} and Mahowald therefore argue that interpretationism offers an alternative to bibliotechnism. If attributing beliefs and intentions to LLMs explains their behavior well (that is, accurately, across many circumstances, and tractably), then they can be said to have such attitudes, understood in this deflationary way, including the referential intentions needed to introduce new names. 

An alternative metasemantic strategy sidesteps the challenges to externalism by drawing instead on conceptual role semantics. On this view, meaning arises from the network of inferential roles a concept plays within a wider system \citep{blockAdvertisementSemanticsPsychology1986}. For \citet{piantadosiMeaningReferenceLarge2022}, the performance of LLMs suggests that they are learning these conceptual roles. Many meaningful concepts, like \doublequoted{justice} or \doublequoted{perpetual motion machine,} lack clear real-world referents and derive their meaning from their position within a web of related concepts. Text is a rich source of evidence for these relationships, since it is produced by humans who use the concepts; so, on their view, LLMs can learn important aspects of the relevant conceptual roles without direct interaction with the world. Block himself, however, held that conceptual role fixes only the narrow aspect of meaning (what's ``in the head''), not reference or truth conditions, which his two-factor theory assigns to a second, external factor. The view also faces familiar objections, such as radical meaning holism: any revision to one part of the conceptual network threatens to change all meanings within the system (but see \citealp{grindrod2024distributional}). There is also a problem specific to LLMs. For Block, a conceptual role is a causal role that mediates between sensory inputs and behavioral outputs, neither of which an LLM has in any straightforward sense, so it is an open question whether the statistical correlations LLMs learn from text instantiate such roles or merely simulate them (see Section~\ref{sec:multimodality-embodiment} for a discussion of multimodal models).

\subsubsection{From Meaning to World Models}
\label{sec:representation-world-models}

\enlargethispage{\baselineskip}Debates about semantic content in LLMs extend beyond their outputs to questions about their internal representations. Machine learning practitioners often use the term \doublequoted{representation} loosely for any activation pattern that correlates with an input feature or mediates between layers.\footnote{At the opposite end, some authors contend that representation is a demanding, personal-level psychological capacity, manifested in behaviors such as drawing a map from memory, and that representational vocabulary should not be applied to the neural mechanisms underlying such behaviors \citep{krakauerWhereDidReal2025}. On this view, applying the term to the internal states of generative AI models would likewise be a nonstarter. By contrast, mainstream naturalistic accounts of representation treat the question whether artificial neural networks have representational content (and, if so, what content) as an empirical one.} However, many philosophers of cognitive science demand a more substantial notion that captures the explanatory role of representations. Many theories of representational content, especially those rooted in naturalistic traditions, agree on two main conditions for content determination, which underlie the first two of Harding's conditions in Section~\ref{subsec:probing-decodability}:\footnote{As with linguistic expressions, some theories specify \emph{what} the contents of mental representations are, while others, usually called psychosemantic theories, explain the facts about a system and its environment \emph{in virtue of which} the representations have those contents. For major statements of naturalistic theories of representation, see \citet{millikanLanguageThoughtOther1984}, \citet{neanderMarkMentalDefense2017}, and \citet{sheaRepresentationCognitiveScience2018}.}

\textbf{Tracking Condition.}
For a pattern of activation $R$ in a neural network to represent a feature $Z$ in the context of a given task, it must track $Z$, in the simplest case by bearing correlational information about $Z$ such that instantiations of $Z$ reliably cause $R$ (\citealp{dretskeKnowledgeFlowInformation1981}).

\textbf{Use Condition.} It must also be the case that the system uses that information to succeed at the task: $R$ represents $Z$ because it drives computations and outputs appropriate for dealing with $Z$ \citep{sheaRepresentationCognitiveScience2018}. If $R$ were altered, the system's behavior should change in a way that makes sense given the putative content of $R$.

However, these two conditions do not provide a standard of correctness for representation on their own. To take a now classic example, consider a frog that snaps at flies. The neural state that triggers the snapping behavior is typically caused by a real fly; but a small dark pellet flicked across the frog's field of view might cause the same state. If a state represents whatever reliably causes it, then we would have to say that the state does not represent \textsc{fly} but something like \textsc{fly-or-pellet}, and that the frog snapping at a pellet did not in fact misrepresent it (this is known as the disjunction problem). Any adequate theory of representation must therefore say what makes a representation correct rather than incorrect \citep{dretskemisrepresentation1986}. Many naturalistic theories appeal to the state's \emph{function} to flesh out that normative constraint. Teleosemantic theories, in particular, hold that states acquire functions they are \emph{supposed to} perform through selection or learning \citep{millikanLanguageThoughtOther1984,sheaRepresentationCognitiveScience2018}. Frogs whose state responded to flies ate better, so detecting flies is what the state was selected for by evolution; it therefore represents \textsc{fly} (or, on some versions, \textsc{frog food}), and it misrepresents when a pellet sets it off. AI systems like LLMs have no such evolutionary history, but their internal states do undergo a selection process via training, which arguably supplies them with normative functions \citep{sheaRepresentationCognitiveScience2018,malloryTeleosemanticsNeuralWord2026}.\footnote{Not all naturalistic theories hold that a state's function must be fixed by its history. For example, \citet{nanayTeleosemanticsWithoutEtiology2014} grounds it in what a state would now contribute to the system, and \citet{bucknerForwardLookingTheoryContent2021} proposes a \doublequoted{forward-looking} theory on which a representation's content is what the agent's own error-correction mechanisms are disposed to make it a better indicator of over time. It is not entirely clear how the second theory might apply to systems like LLMs, whose parameters no longer undergo updates after training.}

As \citet{hardingOperationalisingRepresentationNatural2023} argues, these conditions can be operationalized so that representational claims about LLMs become empirically testable. For an activation pattern hypothesized to represent the grammatical number of a sentence's subject, the Tracking Condition is tested by whether a probe decodes the subject's number from held-out sentences (Section~\ref{subsec:probing-decodability}), and the Use Condition by whether removing that information degrades the model's subject-verb agreement (Section~\ref{subsec:role-of-interventions}).

These two tests show that an activation pattern carries decodable information about a feature and that the model's behavior causally depends on it. They do not show that the pattern can be correct or incorrect about the feature; as we have seen, for that we need a standard of correctness. Given such a standard, misrepresentation too can be tested \citep{hardingOperationalisingRepresentationNatural2023}.\footnote{This diagnostic is Harding's operationalization of her \doublequoted{Misrepresentation} criterion. As \citet{chalmersPropositionalInterpretabilityArtificial2025} remarks, the possibility of misrepresentation seems less a principle for determining mental content than a condition of adequacy on a theory of content determination; this is why the test holds only relative to such a theory.} In our example, the model might wrongly predict a plural verb for a sentence with a singular subject; in this case, the probe might read the activation pattern as \textsc{plural}. If intervening to shift the activation pattern toward what the probe decodes as \mbox{\textsc{singular}} restores the prediction of a singular verb, this provides defeasible evidence that the error was an instance of misrepresentation. The intervention is designed to change only what the activation pattern encodes about the subject's number, and it leaves the computations downstream of the activation pattern as they were. Had a correct representation been misused downstream, the probe should have read \textsc{singular} to begin with, and there would have been nothing in the activation pattern to correct.

Empirical research using probes and causal interventions provides converging evidence that LLMs represent syntactic features (see \citealp{milliereLanguageModelsModelsforthcoming} for a review). This is consistent with the hypothesis that next-token prediction puts strong selection pressure on the internal states of LLMs to track the syntactic roles of tokens. But that is a narrowly intra-linguistic function, which shapes internal states for minimizing prediction error over text rather than for tracking extra-linguistic properties. A further question is whether LLMs can acquire representations \emph{about the world}, that is, about extra-linguistic entities, properties, and events. On the naturalistic picture just sketched, they would need both appropriate causal-informational relations to the world and a learning history that has given them the function of carrying this information. The causal-informational link, though indirect, plausibly runs through the training corpus, which is itself causally shaped by human interaction with the world (Section~\ref{sec:meaning-reference}). Next-token prediction by itself may not be an objective that endows internal states with the requisite world-involving function \citep{butlinSharingOurConcepts2021}, though successful prediction arguably already selects for some sensitivity to worldly structure. \citet{molloVectorGroundingProblem2025} suggest that the requisite selection history can be found in the \emph{post-training} of LLMs, particularly in fine-tuning on human preferences, where internal states are selected for their contribution to outputs that satisfy world-involving norms such as factual accuracy. If this is right, systems trained entirely on text can acquire representations about extra-linguistic reality.

A related, if more nebulous, question is whether generative AI models learn \doublequoted{world models.} Building on \citet{yildirimTaskStructuresWorld2023}, we can define a world model as a structure-preserving, behaviorally efficacious representation (or set of representations) of the entities, relations, or processes in a system's environment. \doublequoted{Structure-preserving} is best read through structural correspondence theories of representation, on which the relation the Tracking Condition requires can be structural rather than causal \citep{sheaRepresentationCognitiveScience2018,williamsCanStructuralCorrespondences2025}. A set of internal states represents a domain by instantiating relations (for example, geometric relations in an activation space) that mirror the relations among entities in the domain. Structural similarity alone cannot ground content, since such correspondences are ubiquitous. In line with the Use Condition, the system must also exploit the correspondence, so that its success at its task depends on it. 

\begin{figure}[!tp]
    \centering
    \includegraphics{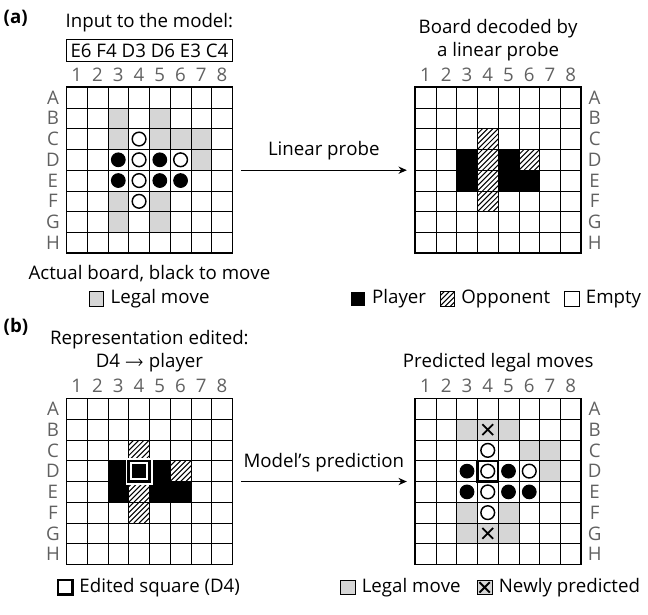}
    \caption{\textbf{Othello-GPT's internal board} (adapted from \citealp{nandaEmergentLinearRepresentations2023}). (a) The model receives only a sequence of six move tokens as input; a linear probe on its activations recovers the state of the board, classifying each square relative to the player to move as player, opponent, or empty. (b) Pushing the representation of D4 toward ``player'' makes the model predict two moves (B4, G4) that are legal only on that counterfactual board.}
    \label{fig:othello-gpt}
\end{figure}

The most compelling evidence that transformers, and so possibly LLMs, can meet this minimal definition comes from models trained in formally constrained domains. Othello-GPT is a small language-model-like system that \citet{liEmergentWorldRepresentations2023} trained on sequences of moves from games of the board game Othello instead of natural language. After training, it predicts legal moves with almost perfect accuracy. \citet{nandaEmergentLinearRepresentations2023} found that a linear probe could decode the occupancy of each square of the board (whether it is occupied by the current player, or by the opponent, or empty) from the model's activations (Figure~\ref{fig:othello-gpt}a). Furthermore, intervening to \doublequoted{flip} the representation of a board square changed the model's next-move prediction in a way that was legal on the counterfactual board (Figure~\ref{fig:othello-gpt}b). Othello-GPT thus appears to be an interesting case of a system that has acquired a world model in this minimal sense: its success at making legal moves depends on the integrity of its internal map of the board. Whether LLMs can exploit structural correspondences to real-world structures is more controversial \citep{molloVectorGroundingProblem2025,williamsCanStructuralCorrespondences2025}.

The definition leaves open two questions about how stringent the criteria should be. First, must the representations that make up the world model be globally coherent? A globally coherent model would not just represent individual states or relations but would capture the underlying structure of the domain, respecting its global constraints and equivalences. Since the \doublequoted{world} of Othello is a closed formal system with deterministic rules, Othello-GPT might seem a prime candidate. Yet later interpretability work by \citet{LinSchonbrunKarvonenRager2024OthelloGPT} found evidence that Othello-GPT learns to compute the board state using many local decision rules that sometimes conflict but jointly yield a statistically reliable prediction. Their best guess is that it learned a \doublequoted{bag of independent heuristics} rather than a single, succinct algorithm.

Second, what kind of behavioral efficacy is required? A stronger condition, often implicit in cognitive science, is that the representations must support model-based reasoning and planning \citep{wongWordModelsWorld2023}. A world model in this stronger sense is more than a static map that guides immediate responses to inputs or stimuli. It can in principle be used \doublequoted{offline} to simulate possible future states, infer unobserved causes, and evaluate counterfactual scenarios. A system like Othello-GPT is unlikely to meet this standard. Its board representations guide its next-move predictions, but a sophisticated learned policy (a learned mapping from board positions straight to moves) would do that too, and there is no evidence that the model simulates future move sequences (it was trained only to predict legal moves in randomly played games, not to win).\footnote{Though see \citet{jennerEvidenceLearnedLookAhead2024a} for causal evidence that a chess-playing transformer represents its own next move, two plies (half-moves) ahead, in some positions, and uses that representation to choose its current move. \citet{lindseyBiologyLargeLanguage2025} also report causal evidence that an LLM plans ahead, selecting candidate rhyming words before writing a line of poetry and using them to shape the line.}

\subsubsection{Multimodality and Grounding}
\label{sec:multimodality-embodiment}

As we discussed in Section~\ref{sec:generative-ai-beyond-text}, many prominent generative AI systems now integrate several input and output modalities. Since these systems are trained on more than text alone, one might wonder whether they are any more likely than pure language models to represent the external world.

One common strategy for building multimodal systems is to train distinct encoders for text and other modalities (e.g., images) that map their inputs into a shared embedding space. CLIP, for example, consists of a text encoder and an image encoder trained on hundreds of millions of image–caption pairs \citep{radfordLearningTransferableVisual2021}. It uses a contrastive objective that rewards the model for placing matching images and captions close together in the embedding space and mismatched pairs farther apart. Other models can then use such representations to generate new outputs. Many image generation models based on diffusion, for example, use a model like CLIP to encode a text prompt into vectors that guide each denoising step toward producing an image that matches the prompt.

Multimodal embedding spaces are philosophically interesting because they resemble \citeauthor{harnadSymbolGroundingProblem1990}'s \citeyearpar{harnadSymbolGroundingProblem1990} own proposed solution to the grounding problem. In his own words, \doublequoted{symbolic representations must be grounded bottom-up in nonsymbolic representations of two kinds: (1) iconic representations, which are analogs of the proximal sensory projections of distal objects and events, and (2) categorical representations, which are learned and innate feature detectors that pick out the invariant features of object and event categories from their sensory projections} (p.~335). Many multimodal models appear, at first blush, to implement something like this. In CLIP's joint embedding space, the embedding for the word \emph{cat} sits closer to the embeddings for images of cats than to those for images of other things, and likewise for captions. After training, CLIP can identify objects in new images based on the learned associations between images and text.

Whether multimodality solves the grounding problem is in fact contested. On the one hand, the training data of many multimodal models includes nonlinguistic signals like pixel arrays that arguably provide more direct causal links to the external world than text-only models have. But consider CLIP again. Since both images and their captions are shaped by human interactions with the world, CLIP should stand in complex, mediated causal-informational relations to the world, so the Tracking Condition is plausibly met. On a teleosemantic account, however, it is the selection history that fixes the function of the internal states, and CLIP's contrastive learning objective optimizes for matching images with their captions. There is no obvious selection pressure for internal states that track features of the world beyond what is necessary for the matching task, and no clear normative standard for success beyond the matching task itself \citep{molloVectorGroundingProblem2025}. The function of these representations is therefore arguably to track \emph{correlations between modalities}; for example, matching the visual pattern of a cat to the word \emph{cat}. If this is right, then multimodality may enrich the information available to the system, but contrastive pre-training alone may not provide its representations with the world-involving functions required by referential grounding.

\subsection{Reasoning}
\label{sec:reasoning}

Can LLMs reason? The debate is muddled by verbal disputes about the definition of \doublequoted{reasoning.} Some philosophical accounts of reasoning are quite demanding; they treat it as a personal-level process in which a subject changes their mind, forming, revising, or abandoning beliefs or intentions on the basis of other attitudes they hold as \emphasis{reasons}. On this view, a transition between attitudes counts as reasoning only if the agent appreciates the rational support relation between them. \citet{boghossianWhatInference2014}'s influential \doublequoted{Taking Condition}, for example, holds that for a transition to count as an inference, the reasoner must \emph{take} her premises to support her conclusion, and draw it because of that fact.\footnote{Many philosophers use the terms \doublequoted{reasoning} and \doublequoted{inference} interchangeably, though some reserve the former for the more demanding account outlined in this paragraph.} It is controversial whether LLMs have propositional attitudes at all, let alone human-like beliefs and intentions (see Section~\ref{sec:representing-world}); if they do not, it generally follows on this kind of demanding account that LLMs cannot reason.\footnote{There are other arguments against the claim that LLMs can reason or think. For \citet{stoljarWhyChatGPTDoesnt2025}, LLMs cannot think about extra-linguistic reality because they can at best infer conclusions about worldly facts (say, about bananas) from premises that are exclusively about statistical properties of language (the probability of the word \doublequoted{bananas}). Since such inferences are evidentially unsound, they allegedly violate the rationality that thinkers have by their nature. This leaves open the possibility that LLMs reason, but only about \emph{words} themselves. However, if LLMs can acquire representations with extra-linguistic content (Section~\ref{sec:representation-world-models}), this argument has less force.}

Naturalistic approaches often reject such accounts as over-\hskip0pt intellectualized, since they may exclude reasoning that may occur unconsciously or in nonhuman animals. Instead, they characterize reasoning in functional or computational terms. The challenge is then to articulate what makes a transition between representations inferential rather than merely causal or associative, which calls for distinctions among the kinds of computation available to cognitive systems. \citet{sheaMovingContentspecificComputation2023} distinguishes \emph{content-specific} computations, which are correct only because of the particular contents of their inputs and outputs, from \emph{non-content-specific} computations, which apply the same procedure whatever the content. Purely associative transitions are content-specific: they map a specific input pattern to a specific output on the basis of learned statistical correlations. When a neural network maps an array of pixel values to the label \textsc{dog}, or when an LLM learns to produce the token \doublequoted{cat} after \doublequoted{Curiosity killed the}, these are content-specific transitions. Non-content-specific computations, by contrast, are paradigmatic of classical symbolic programs and often thought to underlie the flexibility and generality associated with human reasoning. The inferential rule of \emphasis{modus ponens}, for example, is applied in the same way whatever the premises are about. This is related to the robustness of reasoning: since one rule covers any content, it need not be relearned when the distribution of inputs changes.

\citet{quilty-dunnInferentialTransitions2018} draw a related distinction between associative transitions and \emphasis{bare inferential transitions} (BITs). A BIT is a non-content-specific computation that meets two further constraints. First, its inputs and outputs are \doublequoted{discursive} representations, with a language-like constituent structure. Second, the rule governing the transition is built into the system's architecture and is \doublequoted{logical} in the sense that it is sensitive only to that constituent structure, whatever the representations are about. A BIT can be a fast, unconscious realization of a formal inference. The standard is less demanding than the intellectualist account but still stringent, since it requires a quasi-sentential format and sensitivity to logical relations. 

At the most inclusive end, some theories set lower bounds for inference meant to accommodate flexible cognition in nonlinguistic animals \citep{bucknerRationalInferenceLowest2019}. Reasoning then requires neither a language-like, propositional format nor strictly logical rules. Practical inference can be realized by similarity-based categorization over rich, configural representations such as mental maps, guided by heuristics that are reliable in the animal's usual environment. For an AI system to reason in this minimal sense, its state transitions would have to be guided by generalizable procedures sensitive to the configural structure of its vector embeddings rather than by the activation of memorized input-output patterns \citep[see][]{bucknerSecondThoughtsChainsofThoughtforthcoming}.

Evidence regarding the validity and robustness of reasoning-like behavior in AI is mixed. The best models can now solve competition-level mathematical problems that require valid step-by-step proofs \citep{luongTowardsRobustMathematical2025}. They have also produced machine-checked proofs of previously unproven conjectures, verified step by step by a proof assistant (a program that accepts only valid formal derivations); these include challenging open problems in mathematics \citep{taoAIContributionsErdos2026,alpogeFurmanTwoThirds2026}. Given a behavioral specification, they can autonomously build complex software that would take human engineers weeks to program \citep{adamczewskiMirrorCodeAICan2026}. Despite these remarkable achievements, their success can still depend on features of a problem that have no bearing on its solution. For example, when a trivial counting question is padded with irrelevant details, some models that write out their reasoning before answering get it right with brief reasoning but grow less accurate the longer they reason \citep{gemaInverseScalingTesttime2025}. They may solve rule-induction tasks (inferring a rule from examples) and then fail on structurally identical variants with relabeled symbols \citep{schugThoughtWithoutSystematicity2026}. These failures, reminiscent of those discussed in Section~\ref{subsec:counterfactual-tasks}, are often read as symptomatic of a persistent gap between performance and competence in reasoning. LLMs remain sensitive to irrelevant features of reasoning tasks, as one would expect from a system that had memorized content-specific patterns in its training data. If all they do to solve reasoning problems is to interpolate between memorized training patterns, rather than execute rule-governed inferential transitions, calling it reasoning might seem less appropriate.

A common reply is that humans make similar errors and are still deemed capable of reasoning. Human reasoning shows well-\hskip0pt documented \doublequoted{content effects}: performance on logical tasks depends on the semantic content of the problem and not only on its formal structure \citep{evansConflictLogicBelief1983}. For example, people are more likely to endorse an invalid syllogism if its conclusion is more plausible. On the Wason selection task, which requires choosing which cards to turn over to test a conditional rule, they also answer correctly far more often on versions that involve everyday life scenarios than on abstract versions that have the same logical structure \citep{griggsElusiveThematicmaterialsEffect1982}. Human concepts appear to support both content-specific pattern recognition and rule-based, non-content-specific inference \citep{sheaMovingContentspecificComputation2023}. We can see content effects on reasoning as cases where content-\hskip0pt specific associations either help or hinder non-content-\hskip0pt specific transitions. \citet{lampinenLanguageModelsHumans2024} find similar content effects in the LLMs they tested. On syllogisms and the Wason task, LLMs, like humans, are more accurate when the content supports the logically correct answer, and on syllogisms they are biased in the human direction when content and validity conflict. 

If humans and LLMs exhibit similar content effects, this should not by itself disqualify a system from reasoning. A further question is whether LLMs can also perform rule-governed, non-content-specific transitions. As we saw in Section~\ref{sec:interpretability}, this cannot always be settled by behavior alone. Mechanistic interpretability provides evidence that transformers trained on suitable formal tasks can learn non-content-specific computations that approximate, if not implement, bare inferential transitions. \citet{wuHowTransformersLearn2025} trained a transformer to dereference variables in symbolic programs, that is, to follow chains of assignments such as \texttt{a = 1, b = a, c = b} to the value of a queried variable (e.g., finding the value of \texttt{c}). They found that the transformer develops a systematic, multi-step mechanism for tracking these chains of assignment. Causal interventions showed that the model uses the residual stream (the running vector at each token position, Section~\ref{sec:history-language-models}) as a form of \doublequoted{addressable memory} (storage in which content is written to a given location and later read back from it), with dedicated attention heads moving information between token positions, in a way that tracks the program's structure but is independent of the particular variables and values. This is a clear instance of non-content-specific computation in Shea's sense. Interestingly, this general mechanism is learned in the last phase of training and builds on top of a shallow, position-based heuristic learned earlier, which is overridden only in cases where it fails. Whether this meets the bar for bare inferential transitions depends on whether the model's representations have a discursive format and whether its transitions are governed by a rule built into its architecture, rather than by a mere disposition to follow such a rule. Either way, structure-sensitive, non-content-specific computation can arise in a transformer from statistical learning alone. Whether the same holds for LLMs trained on natural language is a further empirical question. There is evidence that language models far smaller than the largest LLMs form a transferable, content-independent circuit for some syllogistic schemes, although conflicting world knowledge encoded elsewhere in the model can interfere with this circuit \citep{kimMechanisticInterpretationSyllogistic2025}. In LLMs with publicly released weights and tens of billions of parameters, some attention heads appear to abstract tokens into variables while others induce a rule over those variables \citep{yangEmergentSymbolicMechanisms2025}.

Step-by-step reasoning may also be legible in the outputs of language models working through challenging problems. A \doublequoted{chain of thought} (CoT), also known as a \doublequoted{reasoning trace,} is an explicit scratchpad of intermediate steps, typically expressed in natural language, in which a language model decomposes a problem before giving its final answer. LLMs can be prompted to produce a CoT by asking them to \doublequoted{think step by step} \citep{kojimaLargeLanguageModels2022}; since late 2024, they can also be specifically \textit{post-trained} to generate extended CoTs reliably, in which case they are often referred to as \doublequoted{large reasoning models} (LRMs; \citealp{openaiOpenAIO1System2024,deepseek-aiDeepSeekR1IncentivizingReasoning2025}). This additional post-training stage typically involves reinforcement learning that rewards reasoning traces ending in a correct final answer, and may also involve supervised learning on examples of step-by-step solutions. When they were introduced, LRMs substantially outperformed contemporary non-reasoning LLMs on benchmarks in mathematics, competitive programming, and other domains that require multi-step reasoning \citep{deepseek-aiDeepSeekR1IncentivizingReasoning2025}. At the time of writing, these reasoning capabilities have become widespread among language models, many of which can ``reason'' via CoT for extended periods of time.

LRMs are often described as implementing a kind of slow, deliberate reasoning process, as opposed to fast associative transitions \citep{openaiOpenAIO1System2024}. Forcing the model to externalize intermediate steps, and rewarding traces that end in a correct answer, is supposed to instill a more abstract, rule-like procedure that can be redeployed across a wider range of problems. This framing appeals to dual-process theories of reasoning in psychology, on which fast, automatic, associative \doublequoted{System~1} processes coexist with slower, controlled, rule-governed \doublequoted{System~2} processes \citep{kahnemanThinkingFastSlow2011}. On this view, an LLM solving a problem in a single forward pass would be analogous to System 1, while an LRM solving a problem by decomposing it via a step-by-step CoT would be analogous to System 2. This deserves the same caution as dual-process theories of human cognition \citep[for an overview of the debate, see][]{evansDualProcessTheories2013}. Nothing in the transformer architecture itself involves a partition between a \doublequoted{fast} and a \doublequoted{slow} module. Direct answers and extended CoT can be produced by the same network running the same forward pass repeatedly, so the difference lies in how the network is prompted and/or trained, and in how its output tokens are chosen.

Generating reasoning traces may also not be reliable evidence for \latinphrase{bona fide} reasoning \citep{kambhampatiHowReasoningModels2025}. When human reasoning is mediated by external reasoning traces (for example, by writing down each step of a proof on a scratchpad), the output at one step serves as input to the next step in virtue of its content. This is not necessarily the case with LRMs. Their reasoning traces are indeed fed back as input (one token at a time) for them to continue generating the next tokens, but they may not influence the final answer in virtue of their content. 

This general concern is often framed in terms of \textit{faithfulness}, although this term has no agreed definition and is operationalized in a few different ways \citep{lyuFaithfulModelExplanation2024,bucknerSecondThoughtsChainsofThoughtforthcoming}. Some empirical studies assess whether the final answer depends on the content of the reasoning trace. \citet{lanhamMeasuringFaithfulnessChainofThought2023} found that on some tasks, the answer rarely changes even when the reasoning trace is truncated or corrupted. In small transformers trained from scratch on the traces of a maze-solving algorithm, trace validity was only loosely correlated with answer correctness, and models trained on traces from other mazes performed about as well as those trained on correct ones \citep{kambhampatiStopAnthropomorphizingIntermediate2025,stechlySemanticsUnreasonableEffectiveness2025}. Other works test whether the reasoning trace reports what the answer actually depended on, by planting a cue in the prompt that changes the model's answer and checking whether the trace mentions it \citep{turpinLanguageModelsDont2023}. It often does not, though on average the reasoning models tested mention it more often than the non-reasoning ones \citep{chenReasoningModelsDont2025}. Mechanistic interpretability methods also allow researchers to compare a model's explanation for its reasoning to the internal computations that underlie it. A model asked how it added two numbers may describe the standard carrying algorithm even though it internally computed the sum's approximate magnitude and its last digit along separate pathways \citep{lindseyBiologyLargeLanguage2025}.

The fact that a model's external reasoning traces may be unfaithful in these ways does not entail that it does not reason; it only suggests that traces cannot be taken at face value as a record of how the model reached its answers. In our view, reasoning traces are better understood as an auxiliary control channel: the written steps steer the computation toward the kind of internal state that produced correct answers in training, whether or not they describe that computation; depending on the problem, reasoning traces and computations may be more or less tightly coupled.

\begin{figure}[!t]
    \centering
    \includegraphics[width=0.5\textwidth]{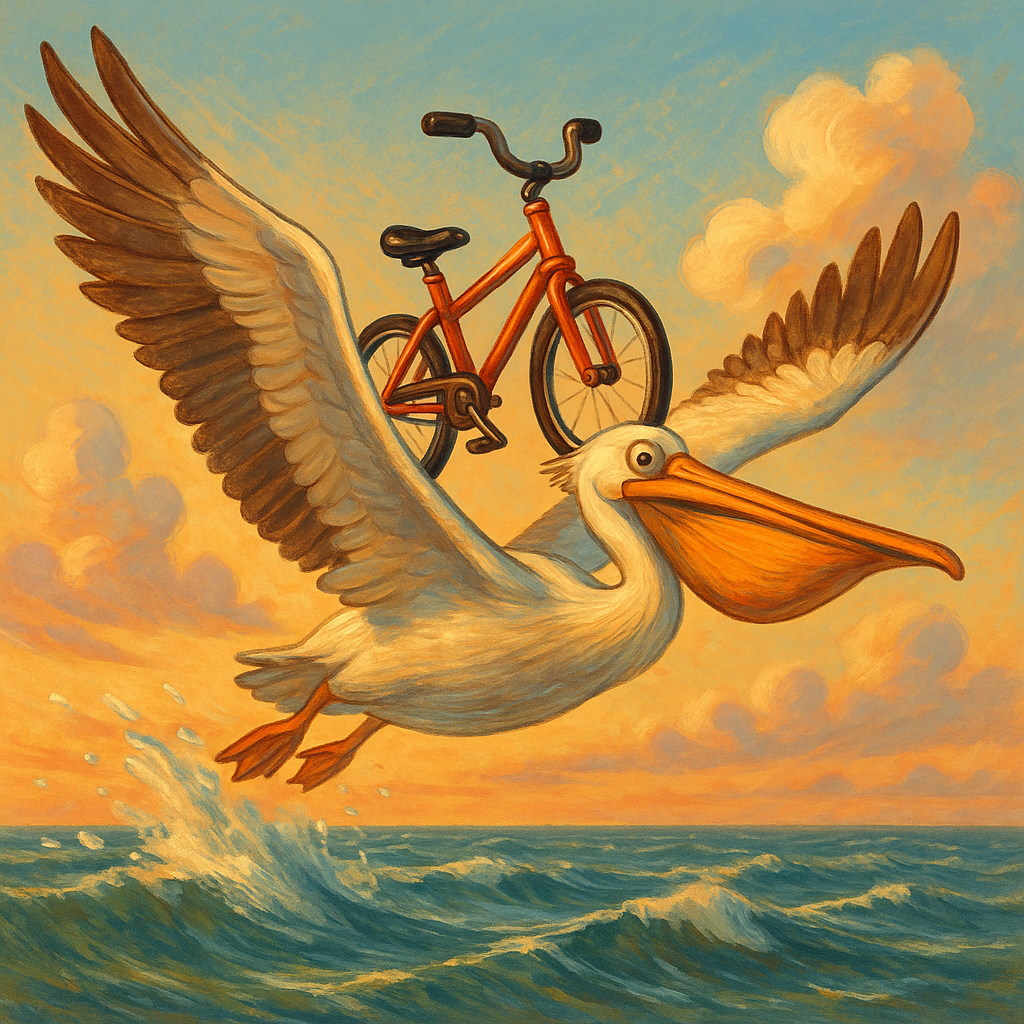}
    \caption{\textbf{An instance of broad generalization via explicit reasoning.} ChatGPT in reasoning mode (\mbox{GPT-5} Thinking) was given the prompt ``A bicycle riding a pelican.'' It wrote a description of the scene with the bicycle as rider, and passed it to the same image generator as the one tested in Figure~\ref{fig:pelican-bicycle} (gpt-image-1); this time, it produced a correct output.}
    \label{fig:reasoning-bicycle-pelican}
\end{figure}

If chain-of-thought training instills rule-like procedures in LRMs, we might expect them to exhibit the broad generalization of Section~\ref{sec:generalization}. Recall from Figure~\ref{fig:pelican-bicycle} that a text-to-image model, given the inverted prompt \doublequoted{A bicycle riding a pelican} directly, defaulted to the familiar arrangement of an agent riding a vehicle. In our test, we gave the same prompt to ChatGPT in reasoning mode, which drew on the same image generator. Its reasoning trace noted that the prompt inverts the usual thematic roles, that is, who does what to whom: the bicycle must now be the rider and the pelican the thing ridden. It then wrote a description of the scene and passed it to the image generator, which correctly rendered a bicycle riding a pelican (Figure~\ref{fig:reasoning-bicycle-pelican}). This success reflects the value of an explicit intermediate reasoning trace.

\subsubsection{Approximating Classical Computation}
\label{sec:approximation-classical-computation}

The mechanistic evidence that transformers learn non-content-specific circuits, together with the serial computation that chains of thought make possible, invites a reexamination of old assumptions about how well ANNs can approximate a classical architecture. Recall the dilemma that \citet{fodorConnectionismCognitiveArchitecture1988} pressed against connectionism (Section~\ref{subsec:controlled-distributional-shift}): either ANNs lack recombinable constituent structure, and so cannot explain the systematicity and productivity of thought, or they have such structure only by implementing a classical architecture. \doublequoted{Radical} connectionists replied that cognitive science should abandon the classical posits altogether, while more moderate connectionists maintain that those posits are illuminating but only \emphasis{approximately} true of the representations and computations in brains and ANNs alike.

\citet{smolenskyProperTreatmentConnectionism1988}, one of the most prominent defenders of this middle ground, compared the classical picture to Newtonian mechanics: an approximate description that is useful but not true at the finest grain. He argued that vector-based operations in ANNs could approximate constituent structure and rule-following. Such approximation does not make ANNs \doublequoted{mere implementations} of classical architectures, because their continuous vector operations retain properties of human cognition that symbolic programs lack. These include generalization by similarity below the level of concepts, graceful degradation under time pressure or damage, and context-sensitivity. The ANNs available at the time lacked strict role-filler independence (representing a structural role, such as the subject of a sentence, independently of whatever fills it), so representations added into one vector interfered with one another. Neural networks in which activity passes once through a fixed stack of layers, known as feed-forward networks, could follow a rule for only as many steps as they had layers. They had no memory in which arbitrary content could be written to and read back from a fixed address, as it can in a conventional digital computer, in which a central processor reads and writes discrete symbols at explicit memory addresses.

These limits have since been eased by more complex neural network architectures. As we have seen, transformers can learn non-content-specific computations, including abstract computations over variables. In these models, the residual stream (the running vector kept for every token position that every block reads from and adds its output to) can be functionally analogous to a read-write memory in a classical computer. That helps explain transformers' success at rule-like processing where earlier ANNs failed, and suggests that the strict dichotomy between classical and connectionist architectures is perhaps better framed as a continuum.

Transformers still approximate classical operations only to a certain depth. Within a single forward pass, a standard transformer has no recurrent connections, that is, no layer that feeds its own output back to itself \citep{merrillExpressivePowerTransformers2024}. As such, the layers of a transformer may approximate a fixed number of classical steps and \emphasis{run out} when an operation must be iterated more deeply. A model that learned to follow a chain of references only five steps deep, for example, is likely to exhibit degraded performance on longer chains. Language models can work around this limitation by writing the intermediate result in their chain of thought and then applying the same operation to it again. \citet{nyeShowYourWork2021} showed this for tasks from long addition to the execution of arbitrary programs, and \citet{merrillExpressivePowerTransformers2024} show that the more intermediate tokens a transformer may write, the larger the class of problems it can solve. As such, producing a CoT can effectively offset the limit of fixed-depth architectures, at a cost in tokens that grows with the CoT's length.

This brings us back to the question with which this section opened. Whether current LLMs can reason depends on both background assumptions and controversial evidence. On normatively rich views that require personal-level attitudes and the taking of premises to support a conclusion, the case for LLM reasoning remains somewhat tenuous. On more naturalistic accounts, which ground reasoning in structure-sensitive, non-content-specific transitions between representations, there is increasingly suggestive mechanistic evidence that transformers can learn such transitions, though whether LLMs rely on them by default remains open.

\subsection{Agency and Consciousness}
\label{sec:agency-consciousness}

A final set of questions concerns whether generative AI systems can be ascribed some form of agency, or even consciousness. These questions have gained attention following the development of so-called \doublequoted{agents,} modular systems that integrate LLMs with external tools, databases, and a \doublequoted{scaffold} of surrounding code that stores memories and plans.\footnote{For an introduction to LLM-based agent systems, see \citet{millierePhilosophicalIntroductionLanguage2024}, section 3.1.2.} \citet{butlinAgencyLanguageAgents} takes a system to be an agent if it is sensitive to the \doublequoted{instrumental value} of its outputs, meaning it can learn to select actions that help achieve a goal over multiple steps. Many LLM-based systems, from chatbots fine-tuned on human preferences to agents given memory and modules for reviewing their own past actions, arguably meet this standard, since feedback about goal achievement has shaped their outputs, during fine-tuning or in use. Butlin further distinguishes agency from having desires, which, he suggests, requires not only pursuing goals but also using them in practical reasoning and acquiring a coherent, integrated set of goals through learning. Most LLM-based agents have their goals specified by designers or users and do not develop them through a process that would create a unified set of personal values, thus arguably falling short of having desires in a substantive, human-like sense. \citet{dungUnderstandingArtificialAgency2024} builds such a criterion into a multidimensional account on which agency comes in degrees. Although LLMs themselves score low on dimensions like autonomy (they act only when prompted), they are goal-directed in his minimal sense, since their behavior is best predicted by ascribing to them the goal of accurate text prediction. On both accounts, LLM-based agents may qualify as minimal agents while falling well short of human agency.

Even if LLM-based systems have some form of agency, it does not follow that they have conscious experiences. In a survey of US adults, 67\% already attributed some possibility of consciousness to ChatGPT, more so among frequent users \citep{colombattoFolkPsychologicalAttributions2024}. By contrast, most philosophers and cognitive scientists working on the question regard current LLMs as unlikely to be conscious \citep{chalmersCouldLargeLanguage2024,butlinConsciousnessArtificialIntelligence2023}. LLMs can generate compelling first-person reports that look like self-ascriptions of subjective experience. In humans, such reports are generally taken at face value. Introspection can be unreliable, but verbal reports typically provide defeasible evidence about someone's experience. The same inference fails for LLMs: however convincing their imitation of experience reports, it cannot be taken as \latinphrase{prima facie} evidence of consciousness, since imitating patterns of human language use is what LLMs are trained to do \citep{birchEdgeSentience2024}. Still, if LLMs can acquire capabilities they were not trained for from a next-token prediction objective, we ought to ask whether current or future systems with a similar architecture could acquire the capacity for conscious experience. Like other debates about the cognitive capacities of LLMs, this calls for empirical research informed by the best available theories. 

Consciousness may seem like a particularly high bar to clear for machines that still clearly lack some of the hallmarks of human intelligence, but it need not correlate with sophisticated cognitive abilities. In fact, there is broad agreement that many species lacking some of these hallmarks are nonetheless conscious, including mammals and birds, and possibly other vertebrates as well as some invertebrates, such as cephalopods and decapod crustaceans \citep{andrewsEvaluatingAnimalConsciousness2025,birchEdgeSentience2024}. Unlike those organisms, however, AI systems do not share a common evolutionary history or physical substrate with humans. Generalizing from the human case is therefore harder, which puts more weight on general theories of consciousness and their computational criteria.

The hypothesis that artificial neural networks running on digital computers could be conscious usually rests on \emphasis{computational functionalism} about consciousness, the view that what makes a physical system conscious is not its physical makeup but whether it implements an appropriate set of computations. If that is right, brains and computers could implement the same consciousness-enabling computations in a completely different physical substrate \citep{chalmersAbsentQualiaFading1995}. Whether LLMs are conscious is then partly an empirical question about whether they implement, or could be modified to implement, the relevant computations at the right level of organization.

Computational functionalism is a controversial view. One of its main rivals, \emphasis{biological naturalism},  holds that only living systems can be conscious \citep{sethConsciousArtificialIntelligence2025}. On related views, consciousness might depend on fine-grained properties of living systems that a coarse-grained computational description leaves out, such as the metabolic processes that evolution has entrenched alongside neural information processing \citep{godfrey-smithMindMatterMetabolism2016,caoMultipleRealizabilitySpirit2022}, or the electrochemical processes that realize neural computation \citep{blockCanOnlyMeat2026}. Artificial neural networks running on digital hardware are very dissimilar to biological nervous systems at this grain, and it could be that such systems are unable to support consciousness even in principle.

If computational functionalism holds, however, it should be possible in principle to identify the computational correlates of consciousness in brains and to ask whether systems like LLMs implement similar computations. \citet{butlinIdentifyingIndicatorsConsciousness2025} survey neuroscientific theories of consciousness compatible with computational functionalism and derive from them a list of \emphasis{indicator properties}: substrate-independent, computational mechanisms that the theories associate with consciousness. On their rubric, the more indicator properties an AI system has, the more plausible it is as a candidate for consciousness. The theories of consciousness considered include, among others: recurrent processing theory, on which what distinguishes conscious from unconscious perception is recurrence, activity in later stages of sensory cortex feeding back to earlier ones rather than a single forward sweep \citep{lammeTrueNeuralStance2006}; global workspace theory, on which consciousness arises when information from a limited-capacity workspace is broadcast to many specialized subsystems (modules) \citep{baarsCognitiveTheoryConsciousness1993}; and higher-order theories, on which a mental state is conscious when the system also represents itself as being in that state \citep{brownUnderstandingHigherOrderApproach2019}. Indicator properties are only as good as the theories they are derived from, however. None of those theories currently draws a broad consensus among experts, and they were validated on humans and animals, not on artificial systems \citep{schwitzgebelAIConsciousnessSkeptical2026,mcclellandAgnosticismArtificialConsciousness2026}. As \citet{michelCheapArtificialConsciousness2026} argues, even a mature and consensual theory of consciousness would only tell us which mechanisms make a state conscious rather than unconscious, and therefore could not by itself settle ascriptions of consciousness to AI systems. Whether a system that instantiates the relevant mechanisms is conscious also depends on enabling conditions that are not fixed by theories of consciousness, such as whether its states represent anything for the system itself \citep{michelCheapArtificialConsciousness2026}.

Even philosophers and scientists who allow that artificial systems could be conscious broadly agree that current transformer-based LLMs fall short of many of these indicator properties \citep{chalmersCouldLargeLanguage2024,butlinConsciousnessArtificialIntelligence2023}. However, this conclusion depends on how indicator properties are abstracted away from their original theory, and on how they are operationalized in artificial neural networks. For example, \citet{gurneeVerbalizableRepresentationsForm2026} identified a set of representations in LLMs that, they suggest, is functionally analogous to a global workspace: it holds on the order of tens of concepts at a time, and its contents seem to be \doublequoted{broadcast} more widely than other representations. However, this \doublequoted{broadcast} may be primarily a matter of downstream influence on model outputs, rather than the dissemination of information to multiple specialized processing modules \citep{chalmersJacobianSpaceGlobal2026}. Moreover, it remains unclear whether these representations constitute a privileged causal mechanism within the model, as opposed to a useful construct for interpreting its internal computations \citep{chalmersJacobianSpaceGlobal2026}.

If computational functionalism is true, none of these objections rules out that future AI systems may be conscious, although there is no guarantee that the relevant computations can be implemented in any feasible AI system in the foreseeable future \citep{schwitzgebelAIConsciousnessSkeptical2026}. Recurrence, for one, can be trivially added to existing neural network architectures \citep{giannouLoopedTransformersProgrammable2023}, and there are already language models based on transformer variants with built-in recurrence \citep{hutchinsBlockRecurrentTransformers2022}.  Likewise, \citet{goldsteinCaseAIConsciousness2026} argue that, if global workspace theory is correct, LLM-based agents might easily be made conscious, if they are not conscious already. It certainly seems difficult for a computational functionalist to conclusively rule out that we might have the capacity to build conscious artificial systems in the near future, though even if we did, we may have no way to know. This does not mean, of course, that developing conscious AI is desirable. In fact, there might be moral risks in developing systems that \emphasis{some} viable theories of consciousness count as conscious and others do not \citep{schwitzgebelAIConsciousnessSkeptical2026}.

\subsection{Concluding Remarks}
\label{sec:concluding-remarks}

Generative AI systems compel us to revisit fundamental questions about creativity, language, and cognition in a new light. They do not settle these debates, but extend them, and sometimes complicate them. They challenge long-held assumptions about what statistical learning can achieve, and they force us to think carefully about the boundary between performance and competence. We can, and presumably must, begin our investigation of LLM competencies by comparing them to our own. But competence, once abstracted from a narrowly human-centric understanding of the term, should be related to the generality and flexibility of the system's behavior and underlying computations rather than resemblance to the human cognitive architecture. This investigation is best viewed as an iterative process in which our conceptions of these competencies and of the mechanisms that implement them inform and revise each other \citep{milliereAnthropocentricBiasLanguage2025}.

Here, as elsewhere, what looks like a substantive disagreement about whether these systems reason or represent may mask an ambiguity in our explanatory targets. Philosophy (alongside computer science, linguistics, and psychology) has an important role to play in advancing these issues by clarifying explanatory targets and making explicit our background theoretical commitments. However, many downstream questions about the capacities and limitations of generative AI also require serious engagement with empirical evidence from behavioral experiments and mechanistic interpretability research.

\bibliography{references}

\end{document}